\pdfoutput=1
\documentclass{article}

\PassOptionsToPackage{numbers}{natbib}
\usepackage[main, final]{neurips_2026}

\usepackage{amsmath, amssymb, mathtools} 
\usepackage{bm}                          
\usepackage{booktabs}                    
\usepackage{enumitem}                    
\usepackage[ruled,lined]{algorithm2e}    
\usepackage{amsmath,amssymb,amsthm}

\theoremstyle{definition}
\newtheorem{definition}{Definition}
\usepackage[utf8]{inputenc} 
\usepackage[T1]{fontenc}    
\usepackage{hyperref}       
\usepackage{url}            
\usepackage{booktabs}       
\usepackage{amsfonts}       
\usepackage{nicefrac}       
\usepackage{microtype}      
\usepackage{xcolor}         
\usepackage{booktabs}     
\usepackage{multirow}     
\usepackage{subcaption}   
\usepackage{graphicx}     
\usepackage{wrapfig}
\usepackage{graphicx}
\usepackage{etoc}

\title{From Small to Large: Cross-Scale Graph Domain Adaptation
via Local-Global Structural Alignment}

\author{%
  \textbf{Ruiyi Fang}$^{1}$\quad
  \textbf{Gezheng Xu}$^{1}$\quad
  \textbf{Qiuhao Zeng}$^{1}$\quad
  \textbf{Zihao Jing}$^{1}$\quad
  \textbf{Jiale Cai}$^{1}$ \\
  \textbf{Zhihao Li}$^{1}$\quad
  \textbf{Hao Zheng}$^{2}$\quad
  \textbf{Xuanting Xie}$^{3}$\quad
  \textbf{Shuo Wang}$^{3}$\quad
  \textbf{Bingheng Li}$^{4}$ \\
  \textbf{Ruizhi Pu}$^{5}$\quad
  \textbf{Zhao Kang}$^{3}$\quad
  \textbf{Charles Ling}$^{1}$\quad
  \textbf{Boyu Wang}$^{1, 6, }$\thanks{Corresponding author.} \\[6pt]
  $^{1}$Western University\quad
  $^{2}$Shenzhen Campus of Sun Yat-sen University \\
  $^{3}$University of Electronic Science and Technology of China \\
  $^{4}$Michigan State University\quad
  $^{5}$Southeast University\quad
  $^{6}$Vector Institute \\[6pt]
  \texttt{\{rfang32,jcai336,zli3446,charles.ling\}@uwo.ca}\quad
  \texttt{ruizhipu@seu.edu.cn} \\
  \texttt{zhengh239@mail.sysu.edu.cn}\quad
  \texttt{libinghe@msu.edu}\quad
  \texttt{zkang@uestc.edu.cn}\\
  \texttt{bwang@csd.uwo.ca} \\
}

\begin{document}

\maketitle

\begin{abstract}
Graph domain adaptation (GDA) aims to transfer knowledge from a labeled source graph to an unlabeled target graph. Existing GDA methods typically assume that the source graph provides sufficiently complete information for reliable cross-domain alignment. However, this assumption is often unrealistic in practice, where only a small sampled source graph may be available due to privacy, annotation, storage, or data-collection constraints. In this paper, we study Cross-Scale Graph Domain Adaptation (\textbf{CSGDA}), where adaptation is performed from a limited-scale source graph to a larger target graph. Our empirical results show that CSGDA exhibits larger local and global discrepancies than conventional GDA, as the source graph provides only limited local structures and limited coverage of the global structure. To address this challenge, we propose a local-global structural alignment framework that, at the local level, augments neighborhood structures to compensate for limited local structural information. At the global level, it extracts global structural patterns and aligns source and target distributions. An adaptive GCN-MLP module then integrates the compensated local structures and extracted global patterns for domain alignment and target prediction. Experiments across multiple graph adaptation benchmarks and sampling ratios demonstrate that our method consistently improves adaptation in the presence of severe source-graph incompleteness. The source code is available at \url{https://github.com/RuiyiFang/LGSA}.
\end{abstract}


\section{Introduction}

Graphs are widely used to model relational data in real-world applications, such as citation networks, social networks, recommender systems~\citep{jin2023dual,li2025disco}, traffic systems, biological systems~\citep{zhuospectral}, and molecules~\citep{jing2026entropy,jing2026scaling,fang2026transfer}.
In many scenarios, however, obtaining node labels for a target graph is expensive or even infeasible, while labeled graphs from related domains may be available. 
Graph domain adaptation (GDA) has therefore been studied to transfer knowledge from a labeled source graph to an unlabeled target graph by reducing cross-domain distribution shifts~\citep{shen2019network,wu2020unsupervised,shi2023improving}.

\begin{figure}[!htbp]
    \centering
    \includegraphics[width=\textwidth]{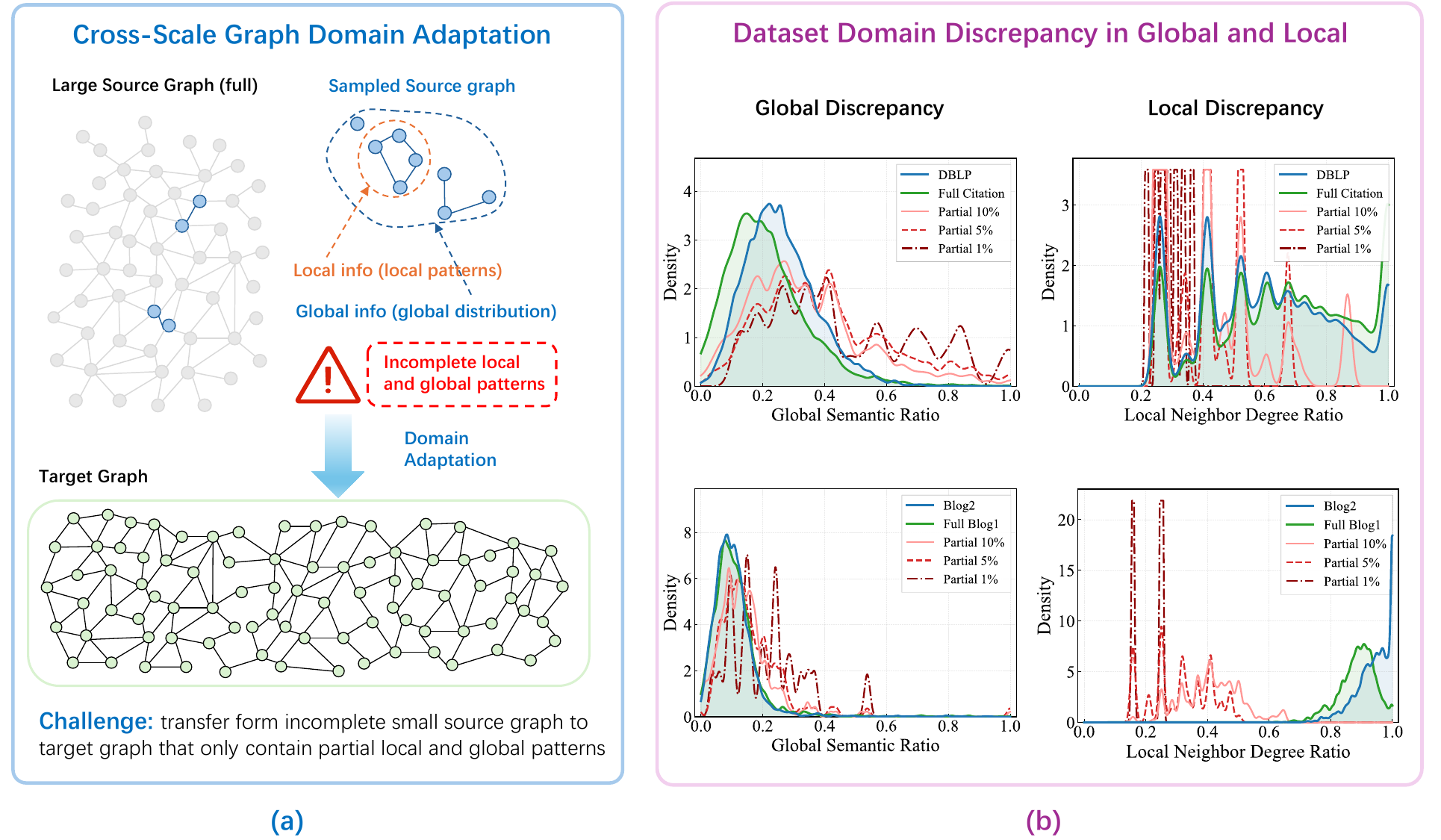}
    \vspace{-2.mm}
\caption{ Overview of cross-scale graph domain adaptation.(a) CSGDA transfers knowledge from a sampled small source graph with incomplete local and global patterns to a larger target graph.
(b) Cross-scale graph pairs exhibit enlarged global and local discrepancies,
motivating our local--global structural alignment framework.}
    \label{fig:overview}
\end{figure}

Despite recent progress, most existing GDA methods implicitly assume that the source graph is sufficiently complete for reliable domain alignment. This assumption is often violated in practice. In practice, the available source graph often covers only a limited portion of the underlying graph, as the full source graph may be inaccessible due to data collection, privacy~\citep{li2026priors,cai2026fuse,zheng2026intra}, storage, annotation, or access constraints.
As illustrated in Fig.~\ref{fig:overview}(a), this setting leads to a new and challenging problem: adapting from a source graph with limited node and structural coverage to a larger target graph.
We refer to this problem as {cross-scale graph domain adaptation} (\textbf{CSGDA}).
CSGDA is fundamentally more difficult than conventional GDA, as the available source graph contains limited local and global structural information. At the local level, limited node-edge information in the source graph weakens the neighborhood contexts required by message passing~\citep{fang2022structure,li2025simplified,huang2023robust}.
At the global level, it yields sparse or biased coverage of source-side structural distributions, making cross-network alignment more challenging. To verify this challenge, we conduct a statistical analysis of cross-scale graph pairs to investigate their discrepancy\footnote {Details on the construction of project features are presented in Section\ref{app:empirical_gap} of the Appendix.}. As shown in Fig.~\ref{fig:overview}(b), it can be observe that source graph is reduced to a limited-scale graph, both local and global information exhibit much larger discrepancies from the target graph than those observed in conventional source-target graph pairs. This makes direct source-target alignment unreliable, since the limited-scale source graph no longer provides a faithful structural basis for matching the target graph.

Motivated by this observation, we propose novel \textbf{Local-Global Structural Alignment} (LGSA), which jointly compensates for local structural incompleteness and mitigates global distributional discrepancy. LGSA contains three key modules. 
The local branch augments the limited-scale source graph with semantically related target nodes to compensate for missing neighborhood contexts and strengthen local structural encoding. 
The global branch captures sparse source-side structural distributions through structural descriptors and an MLP encoder~\citep{AMLP,BQN}, avoiding over-reliance on the incomplete source adjacency. 
The adaptive alignment module further fuses the local and global branches according to their node-wise reliability~\citep{huangnodes,huang2024exploring}, enabling robust target prediction under severe source-side incompleteness. The overall framework is summarized in Fig.~\ref{fig:framework}.

Our main contributions are summarized as follows:
\begin{itemize}
    \item We introduce {cross-scale graph domain adaptation} (\textbf{CSGDA}), a new and challenging task that adapts from a small sampled source graph to a larger unlabeled target graph, and empirically verify that it induces more pronounced local and global discrepancies than conventional GDA.
    \item We propose LGSA, a local-global structural alignment framework that combines local structural augmentation with global structural representation alignment, enabling robust adaptation from limited-scale source graphs.
    \item Experiments on four cross-network benchmarks under source ratios of $1\%$, $5\%$, and $10\%$ show that LGSA achieves the best accuracy in 47 of 48 settings, with gains of up to $8.6\%$ on Citation, while on Blog all methods, LGSA included, remain close to chance.
\end{itemize}

\section{Related Work}

Unsupervised domain adaptation (UDA) is a widely studied transfer learning paradigm that aims to reduce the distribution discrepancy between labeled source domains and unlabeled target domains. Most UDA methods learn domain-invariant representations by mapping different domains into a shared feature space~\citep{zhu2022weakly}, while recent studies further consider challenging scenarios such as domain imbalance, label distribution shift~\citep{jing2021towards,pu2024leveraging}, fairness-aware adaptation~\citep{licell,wang2025dance}, and source-free domain adaptation (SFDA)~\citep{yang2021generalized,xu2025unraveling}.
For graph-structured data, graph domain adaptation (GDA) has been proposed to transfer knowledge across graphs by addressing both feature and structural discrepancies~\citep{shen2019network,shen2024domain,ICLR2026_1cf760a5}. Early methods mainly align source and target node representations. For example, ACDNE~\citep{shen2020adversarial} captures high-order proximity with a $k$-hop PPMI matrix, while CDNE~\citep{shen2020network} minimizes the maximum mean discrepancy (MMD) between cross-network embeddings. Later methods exploit richer graph structures for adaptation. UDAGCN~\citep{wu2020unsupervised} captures both local and global information through dual graph convolution and adversarial training. ASN~\citep{zhang2021adversarial} separates domain-specific and domain-invariant factors to learn transferable features. SOGA~\citep{mao2021source} extends SFDA to graphs by enforcing structural consistency among target nodes, and GraphAE~\citep{yan2020graphae} mitigates degree-distribution-induced structural shifts by aligning router embeddings.
Recent studies further investigate more fine-grained structural discrepancies in GDA~\citep{fang2026saga,wang2025multi,ICLR2026_b1b511c6}. SpecReg~\citep{you2022graph} derives an optimal-transport-based GDA bound and regularizes GNNs via spectral smoothness and maximum frequency response. JHGDA~\citep{shi2023improving} models hierarchical structural shifts across multiple graph levels. ALEX~\citep{yuan2023alex} constructs a label-shift-enhanced augmented graph view using low-rank adjacency approximation, while SGDA~\citep{qiao2023semi} introduces trainable perturbations to reduce marginal distribution shifts through adversarial learning. GraphAlign~\citep{huang2024can} studies UGDA from a data-centric perspective, generating a small transferable source graph under alignment and rescaling principles so that a standard GNN trained with ERM can better generalize to the unlabeled target graph. GAA~\citep{fang2025benefits} reveals node attribute discrepancy as a critical factor in GDA and proposes a cross-channel module to jointly fuse and align attribute and topology views across graphs. HGDA~\citep{fang2025homophily} identifies homophily discrepancy as an overlooked source of domain shift and mitigates it by using mixed filters to smooth graph signals for homophily alignment. RSGDA~\citep{fang2026graph} addresses GDA under unknown homophily levels by reconstructing homophilic and heterophilic graph variants and aligning corresponding structures across domains. DGSDA~\citep{yang2025disentangled} disentangles attribute and topology alignment in the graph spectral domain and employs Bernstein polynomial filters to flexibly align graph spectral characteristics without expensive eigen decomposition. SLOGAN~\citep{luo2025sparse} improves UGDA by discovering sparse causal features, performing generative interventions to break spurious cross-domain correlations, and calibrating target pseudo-labels adaptively. Beyond domain adaptation, graph representation learning has also advanced through graph transformers~\citep{DUALFormer,UGCFormer,zhuorethinking}, graph clustering~\citep{FPGC,PFGC,AGCN,KCoT}, and graph foundation models~\citep{Benchmark,wang2025multi,he2026structure}.

\section{Methodology}
\label{sec:method}

\subsection{Problem Formulation}
\label{sec:problem}

\textbf{Notations.}
An undirected graph is denoted by
$G=\{\mathcal V,\mathcal E,\mathbf A,\mathbf X,\mathbf Y\}$, where $\mathcal V$ and $\mathcal E$
are the node and edge sets.
The adjacency matrix $\mathbf A\in\mathbb R^{N\times N}$ encodes the graph topology
($\mathbf A_{ij}=1$ iff $(i,j)\in\mathcal E$); the feature matrix
$\mathbf X\in\mathbb R^{N\times d}$ stores $d$-dimensional node features; for a labeled graph,
$\mathbf Y\in\mathbb R^{N\times C}$ denotes the one-hot label matrix over $C$ classes.
Throughout the paper, $\widehat{\mathbf A}$ denotes the symmetric normalization of the input
adjacency matrix.

\begin{definition}[{Cross-Scale Graph Domain Adaptation}]
\label{def:CSGDA}
Let $G^{\mathrm S}_{\mathrm{full}}=\{\mathcal V^{\mathrm S}_{\mathrm{full}},
\mathcal E^{\mathrm S}_{\mathrm{full}},
\mathbf A^{\mathrm S}_{\mathrm{full}},
\mathbf X^{\mathrm S}_{\mathrm{full}},
\mathbf Y^{\mathrm S}_{\mathrm{full}}\}$ denote a fully labeled source graph with $N^{\mathrm S}_{\mathrm{full}}=|\mathcal V^{\mathrm S}_{\mathrm{full}}|$ nodes,
and let
$G^{\mathrm T}
=
\{\mathcal V^{\mathrm T},\mathcal E^{\mathrm T},\mathbf A^{\mathrm T},\mathbf X^{\mathrm T}\}$
denote an unlabeled target graph with $N^{\mathrm T}=|\mathcal V^{\mathrm T}|$ nodes.
In CSGDA, the source-side supervision available at training time is not the entire
$G^{\mathrm S}_{\mathrm{full}}$, but a node-induced subgraph
\begin{equation}
G^{\mathrm S}
=
\mathcal S_{\rho}(G^{\mathrm S}_{\mathrm{full}})
=
\{\mathcal V^{\mathrm S},\mathcal E^{\mathrm S},\mathbf A^{\mathrm S},\mathbf X^{\mathrm S},\mathbf Y^{\mathrm S}\},
\qquad
\rho=N^{\mathrm S}/N^{\mathrm S}_{\mathrm{full}}\in(0,1],
\end{equation}
where $\mathcal{S}_{\rho}$ denotes a node-induced subgraph sampling operator that selects source nodes and retains the edges, features, and labels induced on the sampled node set, and details can be found in Appendix~\ref{appendix:sampling}.
We focus on the cross-scale regime $N^{\mathrm S}\ll N^{\mathrm T}$ induced by a small sample rate $\rho$.
The goal is to learn a node classifier
$f_{\theta}:(\mathbf A,\mathbf X)\mapsto \widehat{\mathbf Y}$
using only $G^{\mathrm S}$ and $G^{\mathrm T}$, and to predict
$\widehat{\mathbf Y}^{\mathrm T}\in\mathbb R^{N^{\mathrm T}\times C}$. In our experiments, we instantiate this cross-scale regime with
$\rho\in\{1\%,5\%,10\%\}$, corresponding to increasingly limited source-side
supervision.
\end{definition}

\subsection{Framework Overview}
\label{sec:overview}

\begin{wrapfigure}{r}{0.45\linewidth}
    \vspace{-15pt}
    \centering
    \includegraphics[width=1\linewidth]{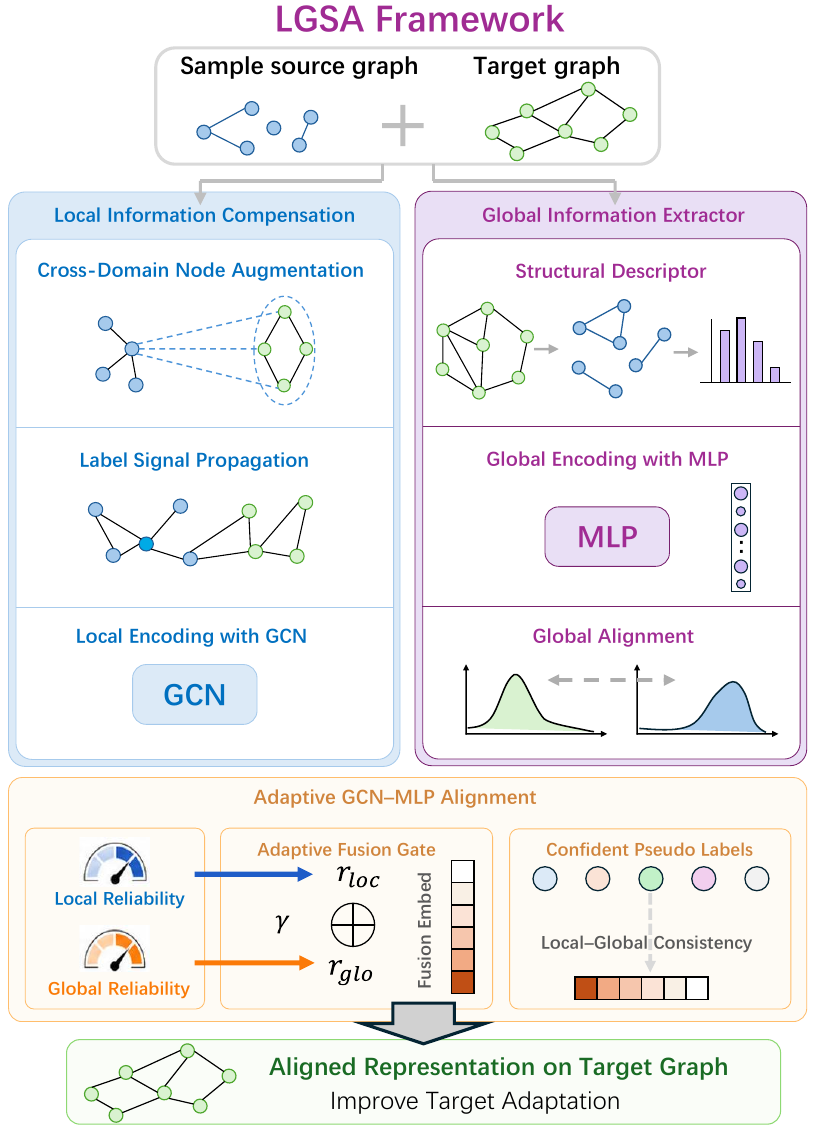}
    \caption{Overview of \textbf{LGSA}: a local GCN branch and a global MLP branch fused by an adaptive alignment module.}
    \label{fig:framework}
    \vspace{-18pt}
\end{wrapfigure}

We propose \textbf{LGSA}, a two-branch framework for CSGDA, illustrated
in Fig.~\ref{fig:framework}. The \textbf{local branch} compensates for the missing neighborhood
structure of $G^{\mathrm S}$ by augmenting it with cross-domain edges to semantically similar target-side nodes, propagating source labels along these edges as input signals, and encoding the augmented graph with a GCN. The \textbf{global branch} extracts per-node structural descriptors and encodes them with an MLP without graph message passing, thereby decoupling representation learning from the incomplete source
adjacency at the propagation level, and aligns the descriptor distributions across domains.
An \textbf{adaptive GCN--MLP alignment} module then estimates per-node reliability of each branch, fuses the two embeddings via an adaptive gate~\citep{Xu_2025_ICCV}, and enforces local-global consistency on target-side embeddings, while confident pseudo-labels provide additional target supervision for the fused classifier. Superscripts $\mathrm S$ and $\mathrm T$ denote source and target domain quantities, respectively.

\subsection{Local Information Compensation}
\label{sec:local}

\textbf{Cross-Domain Node Augmentation.}
Because $G^{\mathrm S}$ retains only a small fraction of $G^{\mathrm S}_{\mathrm{full}}$, the
local topology around each source node can be severely incomplete.
For each $v_s\in\mathcal V^{\mathrm S}$, we augment its neighborhood~\citep{GOUDA,JAM} with the top-$M$ target
nodes by feature-space cosine similarity ($M$ is a hyperparameter):
\begin{equation}
\mathcal N_{\mathrm{aug}}(v_s)
=
\operatorname{TopM}_{v_t\in\mathcal V^{\mathrm T}}
\cos\!\left(\mathbf x^{\mathrm S}_{v_s},\mathbf x^{\mathrm T}_{v_t}\right).
\end{equation}
The augmented edge set and the augmented source-side graph are
\begin{equation}
\label{eq:aug-edges}
\mathcal E_{\mathrm{aug}}
=
\bigl\{\{v_s,v_t\}:v_s\in\mathcal V^{\mathrm S},\,v_t\in\mathcal N_{\mathrm{aug}}(v_s)\bigr\},
\qquad
\widetilde G^{\mathrm S}
=
\{\widetilde{\mathcal V}^{\mathrm S},
\mathcal E^{\mathrm S}\cup\mathcal E_{\mathrm{aug}},
\widetilde{\mathbf A}^{\mathrm S},
\widetilde{\mathbf X}^{\mathrm S}\},
\end{equation}
where $\widetilde{\mathcal V}^{\mathrm S}=\mathcal V^{\mathrm S}\cup\bigcup_{v_s}\mathcal N_{\mathrm{aug}}(v_s)$,
the adjacency
$\widetilde{\mathbf A}^{\mathrm S}\in\mathbb R^{|\widetilde{\mathcal V}^{\mathrm S}|\times|\widetilde{\mathcal V}^{\mathrm S}|}$
is induced by $\mathcal E^{\mathrm S}\cup\mathcal E_{\mathrm{aug}}$, and
$\widetilde{\mathbf X}^{\mathrm S}$ stacks the corresponding features.

\textbf{Label Signal Propagation.}
To inject source supervision into the augmented neighborhood, we propagate label signals~\citep{huang2025enhancing,FPA} on
$\widetilde{\mathbf A}^{\mathrm S}$ for $T$ iterations, initialized by the source labels
$\mathbf Y^{\mathrm S}$ on the original source nodes and by zero vectors on the augmented
target-side nodes. The propagation uses a teleport coefficient $\alpha\in[0,1]$ to preserve
the original source supervision during diffusion, and produces the soft label-signal matrix
$\widetilde{\mathbf Y}^{\mathrm S}$ over $\widetilde{\mathcal V}^{\mathrm S}$.
The rows of $\widetilde{\mathbf Y}^{\mathrm S}$ over augmented target-side nodes serve as soft
label signals, while the original source labels $\mathbf Y^{\mathrm S}$ are retained for
supervised training. $\widetilde{\mathbf Y}^{\mathrm S}$ enters the local branch \textbf{only} as an
input-side signal on $\widetilde G^{\mathrm S}$.

\textbf{Local Encoding with GCN.}
An $L$-layer GCN with parameters $\{\mathbf W_{\mathrm{loc}}^{(l)}\}_{l=0}^{L-1}$ shared across
domains encodes both graphs:
\begin{equation}
\mathbf H^{(l+1)}
=
\mathrm{ReLU}
\!\left(
\widehat{\mathbf A}
\mathbf H^{(l)}
\mathbf W_{\mathrm{loc}}^{(l)}
\right),
\qquad
(\widehat{\mathbf A},\mathbf H^{(0)})\in
\bigl\{
(\widehat{\widetilde{\mathbf A}}^{\mathrm S},
[\widetilde{\mathbf X}^{\mathrm S}\,\|\,\widetilde{\mathbf Y}^{\mathrm S}]),\,
(\widehat{\mathbf A}^{\mathrm T},
[\mathbf X^{\mathrm T}\,\|\,\mathbf 0])
\bigr\}.
\end{equation}
For the target-side forward pass, zero label-signal channels are appended to keep the input
dimension consistent.
We retain the original source-node embeddings from the source-side forward pass
as $\mathbf H_{\mathrm{loc}}^{\mathrm S}$ and discard the augmented target-side
outputs. The target embeddings $\mathbf H_{\mathrm{loc}}^{\mathrm T}$ are obtained
from the forward pass on $G^{\mathrm T}$. A shared linear classifier produces
the local logits $\mathbf Z_{\mathrm{loc}}^{\mathrm S}$ and
$\mathbf Z_{\mathrm{loc}}^{\mathrm T}$.

\textbf{Local Loss Alignment.}
Let $\bar{\mathbf h}_{\mathrm{loc},c}^{\mathrm S}$ and $\bar{\mathbf h}_{\mathrm{loc},c}^{\mathrm T}$
denote the class-$c$ embedding prototypes computed on the source (using $\mathbf Y^{\mathrm S}$)
and on the confident target subset $\mathcal V^{\mathrm T}_{\mathrm{conf}}$ (using current pseudo
labels; see \S\ref{sec:adaptive}).
The local branch is trained by source CE plus class-prototype matching:
\begin{equation}
\label{eq:loss-loc}
\mathcal L_{\mathrm{loc}}
=
\mathrm{CE}
\!\left(
\mathbf Z_{\mathrm{loc}}^{\mathrm S},\,
\mathbf Y^{\mathrm S}
\right)
+
\sum_{c=1}^{C}
\bigl\|
\bar{\mathbf h}_{\mathrm{loc},c}^{\mathrm S}
-
\bar{\mathbf h}_{\mathrm{loc},c}^{\mathrm T}
\bigr\|_2^2.
\end{equation}
Classes without confident target pseudo labels skip the corresponding prototype term.

\subsection{Global Information Extractor}
\label{sec:global}

Sampling distorts not only local neighborhoods but also node-level 
structural statistics: degree and $k$-hop neighborhood size are 
systematically smaller on $G^{\mathrm S}$ than on $G^{\mathrm T}$. 
The global branch encodes such statistics as a structural descriptor 
$\boldsymbol\Phi$ and feeds it, together with node features, into an 
MLP. Without message passing over the incomplete adjacency, 
representation learning is decoupled from edge incompleteness at the 
propagation level, and the mean-embedding alignment below directly 
absorbs the sampling-induced first-moment shift in $\boldsymbol\Phi$.

\textbf{Structural Descriptor.} For each node $v$, we stack four scalar topological statistics into
$\boldsymbol\phi(v) = \bigl(\deg(v),\,c(v),\,n_2(v),\,n_3(v)\bigr)^{\top}$,
where $\deg(v)$ is the degree, $c(v)$ the clustering coefficient, and $n_k(v)$ the size of the
$k$-hop neighborhood.
Stacking $\boldsymbol\phi(v)$ over the source and target node sets yields
$\boldsymbol\Phi^{\mathrm S}$
and
$\boldsymbol\Phi^{\mathrm T}$.

\textbf{Global Encoding with MLP.}
A shared MLP encodes node features concatenated with descriptors:
\begin{equation}
\mathbf H_{\mathrm{glo}}^{\mathrm S}
=
\mathrm{MLP}
\!\left([\mathbf X^{\mathrm S}\,\|\,\boldsymbol\Phi^{\mathrm S}]\right),
\qquad
\mathbf H_{\mathrm{glo}}^{\mathrm T}
=
\mathrm{MLP}
\!\left([\mathbf X^{\mathrm T}\,\|\,\boldsymbol\Phi^{\mathrm T}]\right),
\end{equation}
where $[\,\cdot\,\|\,\cdot\,]$ denotes column-wise concatenation.
A linear classifier $(\mathbf W_{\mathrm{glo}}^{\mathrm{cls}},\mathbf b_{\mathrm{glo}}^{\mathrm{cls}})$
shared across domains produces the global logits
$\mathbf Z_{\mathrm{glo}}^{\mathrm S}$ and
$\mathbf Z_{\mathrm{glo}}^{\mathrm T}$.

\textbf{Global Alignment Loss.}
Letting $\bar{\mathbf h}_{\mathrm{glo}}^{\mathrm S}$ and $\bar{\mathbf h}_{\mathrm{glo}}^{\mathrm T}$
denote the mean global embeddings over $\mathcal V^{\mathrm S}$ and $\mathcal V^{\mathrm T}$, the
global branch is trained by source CE plus marginal-mean alignment:
\begin{equation}
\label{eq:loss-glo}
\mathcal L_{\mathrm{glo}}
=
\mathrm{CE}
\!\left(
\mathbf Z_{\mathrm{glo}}^{\mathrm S},\,
\mathbf Y^{\mathrm S}
\right)
+
\bigl\|
\bar{\mathbf h}_{\mathrm{glo}}^{\mathrm S}
-
\bar{\mathbf h}_{\mathrm{glo}}^{\mathrm T}
\bigr\|_2^2.
\end{equation}

\subsection{Adaptive GCN--MLP Alignment}
\label{sec:adaptive}

Both branches now produce embeddings on the same node sets $\mathcal V^{\mathrm S}$ and
$\mathcal V^{\mathrm T}$, which we adaptively fuse using a per-node reliability estimate.

\textbf{Branch Reliability Estimation.}
For each node $v$, branch reliability is given by entropy-normalized confidence~\citep{huangrevisiting,huang2025final}:
\begin{equation}
\label{eq:reliability}
r_{\mathrm{loc},v}
=
1-
\frac{H(\mathrm{softmax}(\mathbf z_{\mathrm{loc},v}))}{\log C},
\qquad
r_{\mathrm{glo},v}
=
1-
\frac{H(\mathrm{softmax}(\mathbf z_{\mathrm{glo},v}))}{\log C},
\end{equation}
where $H(\cdot)$ is the Shannon entropy.

\textbf{Adaptive Fusion Gate.}
The fusion weight is generated by a sigmoid gate~\citep{zeng2026attention,wang2026dynamic} over the reliability gap:
$\gamma_v = \sigma\!\left(\mathrm{softplus}(\omega_g)\, (r_{\mathrm{loc},v}-r_{\mathrm{glo},v}) +b_g \right)$,
 with learnable scalars $\omega_g,b_g$; the softplus parameterization keeps the gate
monotonically increasing in the local-branch reliability advantage.
The fused embedding and logit at node $v$ are
$\mathbf h_v
=
\gamma_v \mathbf h_{\mathrm{loc},v}
+
(1-\gamma_v)\mathbf h_{\mathrm{glo},v}$ and $\mathbf z_v = \mathbf h_v\mathbf W_o+\mathbf b_o$,
where $(\mathbf W_o,\mathbf b_o)$ is an independent fusion classifier.
Stacking $\mathbf z_v$ over $\mathcal V^{\mathrm S}$ and $\mathcal V^{\mathrm T}$ gives
$\mathbf Z^{\mathrm S}$ and
$\mathbf Z^{\mathrm T}$. Since pseudo labels can be noisy~\citep{xu2025unraveling,guo2026addressing}, we retain only confident target nodes and their hard pseudo labels:
\begin{equation}
\mathcal V^{\mathrm T}_{\mathrm{conf}}
=
\bigl\{
v\in\mathcal V^{\mathrm T}
:
\max_{c}\bigl[\mathrm{softmax}(\mathbf z^{\mathrm T}_v)\bigr]_c\geq\tau_p
\bigr\},
\qquad
\widetilde y^{\mathrm T}_{v}
=
\arg\max_{c}
(\mathbf z^{\mathrm T}_{v})_c,
\quad
v\in\mathcal V^{\mathrm T}_{\mathrm{conf}} .
\end{equation}
Both $\mathcal V^{\mathrm T}_{\mathrm{conf}}$ and the pseudo labels
$\{\widetilde y^{\mathrm T}_{v}\}_{v\in\mathcal V^{\mathrm T}_{\mathrm{conf}}}$
are refreshed once per epoch using detached predictions, so that gradients are not
back-propagated through the pseudo-label selection process.
The same pseudo-labels are used to compute
$\bar{\mathbf h}_{\mathrm{loc},c}^{\mathrm T}$ in \S\ref{sec:local}. Let $\widetilde{\mathbf Y}^{\mathrm T}_{\mathrm{conf}}$ denote the corresponding pseudo-label vector/matrix obtained by stacking $\{\widetilde y^{\mathrm T}_{v}\}_{v\in\mathcal V^{\mathrm T}_{\mathrm{conf}}}$. The fused logits are supervised by source labels and confident target pseudo labels:
\begin{equation}
\label{eq:loss-fuse}
\mathcal L_{\mathrm{fuse}}
=
\mathrm{CE}
\!\left(
\mathbf Z^{\mathrm S},\,
\mathbf Y^{\mathrm S}
\right)
+
\mathrm{CE}
\!\left(
\mathbf Z^{\mathrm T}_{\mathrm{conf}},\,
\widetilde{\mathbf Y}^{\mathrm T}_{\mathrm{conf}}
\right),
\end{equation}
where $\mathbf Z^{\mathrm T}_{\mathrm{conf}}$ stacks the rows of $\mathbf Z^{\mathrm T}$ indexed
by $\mathcal V^{\mathrm T}_{\mathrm{conf}}$; the second term is omitted when
$\mathcal V^{\mathrm T}_{\mathrm{conf}}=\varnothing$.

\textbf{Local--Global Consistency.}
To prevent the two branches from drifting on the unlabeled target graph, we enforce contrastive
consistency~\citep{ROSEN,GRASS,wang2024contrastive} between their target-side embeddings.
Each branch embedding is mapped through a 2-layer projection head and $\ell_2$-normalized:
\begin{equation}
\label{eq:proj}
\mathbf q^{\mathrm T}_{\mathrm{loc},v}
=
\frac{g_{\mathrm{loc}}(\mathbf h^{\mathrm T}_{\mathrm{loc},v})}
{\|g_{\mathrm{loc}}(\mathbf h^{\mathrm T}_{\mathrm{loc},v})\|_2},
\qquad
\mathbf q^{\mathrm T}_{\mathrm{glo},v}
=
\frac{g_{\mathrm{glo}}(\mathbf h^{\mathrm T}_{\mathrm{glo},v})}
{\|g_{\mathrm{glo}}(\mathbf h^{\mathrm T}_{\mathrm{glo},v})\|_2}.
\end{equation}
Treating the two views of the same target node as a positive pair~\citep{HEATS,Xu_2023_NeurIPS,Xu_2022_CVPR} (other target nodes as
negatives), the InfoNCE consistency loss is
\begin{equation}
\label{eq:loss-cons}
\mathcal L_{\mathrm{cons}}
=
-\frac{1}{|\mathcal V^{\mathrm T}|}
\sum_{v\in\mathcal V^{\mathrm T}}
\log
\frac{
\exp\!\bigl(\mathbf q_{\mathrm{loc},v}^{\mathrm T\top}\mathbf q_{\mathrm{glo},v}^{\mathrm T}/\tau_c\bigr)
}{
\sum_{u\in\mathcal V^{\mathrm T}}
\exp\!\bigl(\mathbf q_{\mathrm{loc},v}^{\mathrm T\top}\mathbf q_{\mathrm{glo},u}^{\mathrm T}/\tau_c\bigr)
},
\end{equation}
where $\tau_c$ is the contrastive temperature and the denominator includes $u=v$.

\subsection{Overall Training Objective}
\label{sec:overall}
The full objective combines the local and global branches with a balance parameter $\mu$, together with fused supervision and target-side consistency:
\begin{equation}
\label{eq:loss-total}
\mathcal L
=
\mathcal L_{\mathrm{fuse}}
+
\mu \mathcal L_{\mathrm{glo}}
+
(1-\mu)\mathcal L_{\mathrm{loc}}
+
\eta \mathcal L_{\mathrm{cons}},
\end{equation}
where $\mu$ and $\eta$ are trade-off hyper-parameters. The parameters of the whole framework are updated via backpropagation.
%
\section{Experiments}
\label{sec:experiments}

We empirically evaluate \textbf{LGSA} on the standard cross-network node classification benchmarks under our \textbf{cross-scale} setting, where only a small fraction of the source graph is observed at training time, while the target graph is fully accessible (without labels). We aim to answer three research questions: \textbf{(RQ1)} How does \textbf{LGSA} compare with state-of-the-art GDA methods when the source graph is reduced to $1\%$, $5\%$, or $10\%$ of
its original size?
\textbf{(RQ2)} What is the contribution of each component in \textbf{LGSA}?
\textbf{(RQ3)} How sensitive is \textbf{LGSA} to its hyperparameters?

We evaluate on four groups of GDA benchmarks: Airport, Citation, Social, and
ACM~\cite{shen2024balanced}. Airport contains the USA (U), Brazil (B), and
Europe (E) air-traffic networks, where nodes are airports, edges are flight
routes, and labels are four activity levels; these graphs have no native node
attributes, so input features are derived from the graph structure. Citation
includes DBLPv7 (D), ACMv9 (A), and Citationv1 (C), three citation networks
collected from different sources and time periods, with bag-of-words paper
features and five research-area labels. Social consists of two disjoint
BlogCatalog networks, Blog1 (B1) and Blog2 (B2), where nodes are bloggers,
edges are friendships, and labels are six interest groups. To examine
homophily distribution shift, we also use two graphs built on the same set of
ACM papers with three research-field labels: ACM3 (A3) links papers that
share a subject (Paper-Subject-Paper)~\cite{fan2020one2multi}, and ACM4 (A4)
links papers that share an author (Paper-Author-Paper)~\cite{fu2020magnn}.
Because A3 and A4 share nodes, features, and labels, transfer between them
isolates the shift in edge structure and homophily. Every ordered pair of
graphs within a group forms a transfer task, giving 16 tasks in total.
Detailed statistics are deferred to Appendix~\ref{app:datasets}.
For each task, we keep the target graph complete and unlabeled and replace
the source with a sampled subgraph that retains a fraction
$r\!\in\!\{1\%,5\%,10\%\}$ of the original source nodes. The node budget is
split evenly between two samplers. Half is filled by breadth-first expansion
from $K$ random seed nodes, which preserves a few dense local neighborhoods;
the other half is filled by depth-first probes from random seeds, which
scatter nodes across the graph and broaden class and feature coverage. The
source graph is induced on the sampled nodes, so an edge is kept only when
both of its endpoints are sampled. The two samplers reflect two common ways
partial graphs are collected in practice: crawling outward from a few seed
entities, and gathering records scattered across the graph. The choice of
$K$ is discussed in Appendix~\ref{app:bfs_K}.

\begin{table}[t]
  \scriptsize
  \caption{Cross-scale source statistics on Citation and Blog at ratio~$r$.}
  \label{tab:sampled-source}
  \centering
  \setlength{\tabcolsep}{3.2pt}
  \begin{tabular}{l|rr|rr|rr|rr|rr}
    \toprule[0.8pt]
    & \multicolumn{2}{c|}{Full Source}
    & \multicolumn{2}{c|}{Target}
    & \multicolumn{2}{c|}{$r{=}1\%$}
    & \multicolumn{2}{c|}{$r{=}5\%$}
    & \multicolumn{2}{c}{$r{=}10\%$} \\
    Source $\to$ Target
    & \multicolumn{1}{c}{N} & \multicolumn{1}{c|}{E}
    & \multicolumn{1}{c}{N} & \multicolumn{1}{c|}{E}
    & \multicolumn{1}{c}{N} & \multicolumn{1}{c|}{E}
    & \multicolumn{1}{c}{N} & \multicolumn{1}{c|}{E}
    & \multicolumn{1}{c}{N} & \multicolumn{1}{c}{E} \\
    \midrule[0.8pt]
    D $\to$ A
    & 5,484 & 16,234
    & 9,360 & 31,112
    & 55  & 42
    & 274 & 248
    & 548 & 658 \\
    D $\to$ C
    & 5,484 & 16,234
    & 8,935 & 30,196
    & 55  & 42
    & 274 & 248
    & 548 & 658 \\
    A $\to$ D
    & 9,360 & 31,112
    & 5,484 & 16,234
    & 94  & 78
    & 468 & 462
    & 936 & 1,248 \\
    A $\to$ C
    & 9,360 & 31,112
    & 8,935 & 30,196
    & 94  & 78
    & 468 & 462
    & 936 & 1,248 \\
    C $\to$ D
    & 8,935 & 30,196
    & 5,484 & 16,234
    & 89  & 72
    & 447 & 432
    & 894 & 1,186 \\
    C $\to$ A
    & 8,935 & 30,196
    & 9,360 & 31,112
    & 89  & 72
    & 447 & 432
    & 894 & 1,186 \\
    \midrule
    B1 $\to$ B2
    & 2,300 & 66,942
    & 2,896 & 107,672
    & 23  & 38
    & 115 & 712
    & 230 & 2,342 \\
    B2 $\to$ B1
    & 2,896 & 107,672
    & 2,300 & 66,942
    & 29  & 64
    & 145 & 1,186
    & 290 & 3,768 \\
    \bottomrule[0.8pt]
  \end{tabular}
\end{table}

\subsection{Experimental Setup}
\label{sec:setup}

All experiments are implemented in PyTorch on an Intel(R) Xeon(R) Silver
4210R CPU @ 2.40\,GHz with a single NVIDIA RTX A5000 24\,GB GPU. We train
\textbf{LGSA} using the Adam optimiser~\citep{adam} with learning rate in
$[10^{-4},5\!\times\!10^{-4}]$ and weight decay in
$[10^{-4},5\!\times\!10^{-3}]$. Both the GCN and MLP branches are two
layers wide with hidden width 128. The projection heads used for
local--global consistency have projection dimension 16, and dropout is set
to $0.5$. We repeatedly sampled our graph 10 times and trained and tested our model five times with the same partition of each dataset, and then reported the average of ACC.

\section{Baselines}
\label{sec:baselines}

We compare against six representative methods spanning two families:
(i) a graph encoder without domain alignment,
\textbf{GCN}~\citep{kipf2016semi};
and (ii) state-of-the-art GDA methods
\textbf{UDAGCN}~\citep{wu2020unsupervised},
\textbf{GRADE-N}~\citep{wu2023non},
\textbf{JHGDA}~\citep{shi2023improving},
\textbf{SpecReg}~\citep{you2022graph},
\textbf{HGDA}~\citep{fang2025homophily}.
For fairness, every baseline is provided with the \textbf{same} sampled source $\widetilde{{G}}_s$ and full target ${G}^T$ that \textbf{LGSA} uses; no method receives privileged access to the un-sampled portion of ${G}_s$.

\textbf{Cross-scale source construction.}
For every transfer task $G^{\mathrm S}_{\mathrm{full}}\!\rightarrow\!G^{\mathrm T}$, we keep $G^{\mathrm T}$ fully observed and construct the available source graph $G^{\mathrm S}$ by sampling a fraction $\rho\in\{1\%,5\%,10\%\}$ of the original source nodes.
To preserve both \textbf{local cohesion} and \textbf{global coverage}, sampling follows a 50:50 hybrid of breadth-first search (BFS) and depth-first / random node selection: half of the budget grows as $K$ BFS clusters rooted at randomly seeded nodes (yielding dense local sub-graphs that retain structural signatures), while the remaining half is drawn as scattered DFS probes (providing diverse class and feature coverage). Edges between sampled nodes that exist in ${G}^S$ are retained to form the induced sub-graph $\widetilde{{G}}^S$.
Table~\ref{tab:sampled-source} summarises the resulting source sizes on the Citation (ArnetMiner), and Blog benchmarks alongside the fully-observed targets; even at $r{=}10\%$, the sampled source is one to two orders of magnitude smaller than the target in both nodes and edges, creating a substantial cross-scale gap that the model must bridge. Statistics for the remaining benchmark (Airport) and a detailed study of the BFS$:$DFS mixing ratio are in Appendix~\ref{app:sampling_ablation}.

\begin{table*}[!t]
\centering
\small
\caption{Cross-scale node classification accuracy on the Citation and ACM networks under varying source-graph sampling ratios (1\%, 5\%, 10\%).}
\scalebox{0.95}{\begin{tabular}{l|l|cccccc|cc}
\toprule
Ratio & Methods & A$\to$D & D$\to$A & A$\to$C & C$\to$A & C$\to$D & D$\to$C & A3 $\rightarrow$ A4 & A4 $\rightarrow$ A3 \\
\midrule
\multirow{7}{*}{1\%}
 & GCN       & 0.279 & 0.261 & 0.275 & 0.313 & 0.271 & 0.295 & 0.291 & 0.312\\
 & UDAGCN    & 0.316 & 0.310 & 0.328 & 0.314 & 0.315 & 0.325 & 0.323 & 0.311\\
 & GRADE-N   & 0.310 & {0.299} & 0.333 & 0.304 & 0.312 & 0.341 & 0.315 & 0.313\\
 & JHGDA     & 0.345 & 0.254 & \underline{0.354} & {0.313} & 0.239 & 0.240 & 0.304 & 0.321\\
 & SpecReg   & 0.363 & 0.298 & 0.337 & 0.203 & {0.290} & 0.347 & 0.313 & 0.332\\
 & HGDA      & \underline{0.379} & \underline{0.312} & 0.351 & \underline{0.315} & \underline{0.322} & \underline{0.349} & \underline{0.342} & \underline{0.382}\\
 & \textbf{LGSA} & \textbf{0.384} & \textbf{0.350} & \textbf{0.367} & \textbf{0.325} & \textbf{0.369} & \textbf{0.350} & \textbf{0.367} & \textbf{0.391}\\
\midrule
\multirow{7}{*}{5\%}
 & GCN       & 0.313 & 0.309 & 0.341 & 0.343 & 0.322 & 0.419 & 0.429 & 0.416\\
 & UDAGCN    & 0.369 & \underline{0.355} & 0.394 & 0.362 & 0.346 & \textbf{0.461} & 0.401 & 0.432\\
 & GRADE-N   & 0.357 & 0.352 & 0.375 & 0.368 & 0.346 & \underline{0.458} & 0.421 & 0.391\\
 & JHGDA     & 0.382 & 0.299 & 0.396 & \underline{0.388} & \underline{0.387} & 0.406 & 0.383 & 0.399\\
 & SpecReg   & 0.361 & 0.329 & 0.372 & 0.343 & 0.361 & \textbf{0.461} & 0.411 & 0.422\\
 & HGDA      & \underline{0.411} & 0.344 & \underline{0.415} & 0.375 & 0.364 & 0.277 & \underline{0.433} & \underline{0.472}\\
 & \textbf{LGSA} & \textbf{0.429} & \textbf{0.376} & \textbf{0.428} & \textbf{0.400} & \textbf{0.414} & 0.428 & \textbf{0.467} & \textbf{0.493}\\
\midrule
\multirow{7}{*}{10\%}
 & GCN       & 0.519 & 0.491 & 0.552 & 0.520 & 0.512 & 0.535 & 0.504 & 0.595\\
 & UDAGCN    & 0.577 & 0.558 & 0.602 & 0.579 & 0.553 & 0.575 & 0.581 & 0.597\\
 & GRADE-N   & 0.589 & 0.542 & 0.625 & 0.583 & 0.554 & 0.589 & 0.544 & 0.601\\
 & JHGDA     & \underline{0.614} & 0.581 & \underline{0.652} & 0.591 & \underline{0.584} & \underline{0.626} & 0.552 & 0.594\\
 & SpecReg   & 0.566 & 0.534 & 0.598 & 0.573 & 0.556 & 0.581 & \underline{0.612} & \underline{0.615}\\
 & HGDA      & 0.607 & \underline{0.585} & 0.650 & \underline{0.605} & 0.579 & 0.618 & 0.597 & 0.601\\
 & \textbf{LGSA} & \textbf{0.615} & \textbf{0.602} & \textbf{0.689} & \textbf{0.619} & \textbf{0.670} & \textbf{0.645} & \textbf{0.619} & \textbf{0.632}\\
\bottomrule
\end{tabular}}

\label{tab:citation_cross_scale}
\end{table*}

\begin{table*}[!t]
\centering
\small
\caption{Cross-scale node classification accuracy on the Airport and Blog networks under varying source-graph sampling ratios.}
\scalebox{0.95}{\begin{tabular}{l|l|cccccc|cc}
\toprule
Ratio & Methods & U$\to$B & U$\to$E & B$\to$U & B$\to$E & E$\to$U & E$\to$B & B1 $\rightarrow$ B2 & B2 $\rightarrow$ B1\\
\midrule
\multirow{7}{*}{1\%}
 & GCN       & 0.142 & 0.178 & 0.184 & 0.184 & 0.212 & 0.196 & \underline{0.192} & \underline{0.186}\\
 & UDAGCN    & 0.131 & 0.188 & 0.195 & 0.202 & 0.223 & 0.184 & 0.123 & 0.174\\
 & GRADE-N   & 0.124 & 0.191 & 0.213 & 0.228 & 0.209 & \underline{0.261} & 0.187 & 0.116\\
 & JHGDA     & 0.116 & \underline{0.228} & \underline{0.239} & 0.193 & 0.297 & 0.250 & 0.161 & 0.121\\
 & SpecReg   & 0.128 & 0.203 & 0.215 & 0.204 & \underline{0.299} & 0.242 & 0.137 & 0.181\\
 & HGDA      & \underline{0.211} & 0.214 & 0.226 & \underline{0.231} & 0.213 & 0.193 & 0.183 & 0.141\\
 & \textbf{LGSA} & \textbf{0.232} & \textbf{0.244} & \textbf{0.252} & \textbf{0.252} & \textbf{0.318} & \textbf{0.275} & \textbf{0.202} & \textbf{0.200}\\
\midrule
\multirow{7}{*}{5\%}
 & GCN       & 0.310 & 0.305 & 0.286 & 0.198 & 0.205 & 0.278 & 0.155 & 0.171\\
 & UDAGCN    & 0.307 & 0.317 & 0.230 & 0.154 & 0.275 & 0.223 & 0.174 & 0.191\\
 & GRADE-N   & 0.310 & \underline{0.348} & 0.285 & 0.195 & 0.199 & 0.275 & 0.163 & 0.198\\
 & JHGDA     & \underline{0.366} & 0.320 & 0.298 & 0.177 & \underline{0.276} & 0.201 & \underline{0.176} & 0.179\\
 & SpecReg   & 0.342 & 0.338 & \underline{0.311} & \underline{0.201} & 0.225 & 0.290 & 0.151 & 0.203\\
 & HGDA      & 0.312 & 0.316 & 0.289 & 0.176 & 0.251 & \underline{0.294} & 0.145 & \underline{0.208}\\
 & \textbf{LGSA} & \textbf{0.377} & \textbf{0.363} & \textbf{0.315} & \textbf{0.228} & \textbf{0.290} & \textbf{0.305} & \textbf{0.178} & \textbf{0.216}\\
\midrule
\multirow{7}{*}{10\%}
 & GCN       & {0.250} & 0.288 & 0.292 & 0.220 & 0.313 & \underline{0.325} & 0.117 & 0.192\\
 & UDAGCN    & 0.300 & 0.265 & 0.349 & 0.276 & 0.341 & 0.294 & 0.102 & 0.211\\
 & GRADE-N   & 0.290 & 0.311 & \underline{0.391} & 0.222 & 0.303 & 0.272 & 0.118 & 0.188\\
 & JHGDA     & 0.244 & 0.314 & 0.390 & 0.219 & \underline{0.348} & 0.310 & \underline{0.163} & 0.211\\
 & SpecReg   & \underline{0.318} & \underline{0.325} & 0.333 & 0.270 & 0.301 & 0.319 & \underline{0.163} & \underline{0.225}\\
 & HGDA      & 0.314 & 0.313 & 0.374 & \underline{0.296} & 0.319 & 0.317 & 0.113 & 0.215\\
 & \textbf{LGSA} & \textbf{0.326} & \textbf{0.359} & \textbf{0.405} & \textbf{0.308} & \textbf{0.366} & \textbf{0.326} & \textbf{0.175} & \textbf{0.228}\\
\bottomrule
\end{tabular}}
\label{tab:airport_cross_scale}
\end{table*}
\subsection{Cross-scale Cross-network Node Classification (RQ1)}
\label{sec:main_results}

Tables~\ref{tab:citation_cross_scale} and~\ref{tab:airport_cross_scale}
report ACC under source ratios $r\!\in\!\{1\%,5\%,10\%\}$; in each column,
the best result is in bold and the second best is underlined. Three
observations can be made.
First, CSGDA is challenging for existing methods. On Citation, baseline
accuracy drops from $0.49$--$0.65$ at $r{=}10\%$ to $0.20$--$0.38$ at
$r{=}1\%$, and on Airport at $r{=}1\%$, 32 of the 36 baseline results fall
below the four-class chance level of $0.25$. This confirms that the sampled
source graph is not merely smaller, but incomplete in both nodes and
induced edges, making source--target alignment substantially harder.
Second, \textbf{LGSA} is the best method in 47 of the 48 transfer--ratio
settings. On Citation, its average margin over the strongest baseline of
each transfer is $1.9\%$, $1.0\%$, and $2.9\%$ at $r{=}1\%$, $5\%$, and
$10\%$. The gain is largest at $r{=}10\%$, where the average rises from
$0.611$ to $0.640$, \textbf{LGSA} reaches $0.689$ on A$\to$C, and the
largest single gain is on C$\to$D ($0.584\to0.670$). The only exception
is D$\to$C at $r{=}5\%$, where UDAGCN and SpecReg reach $0.461$ against
$0.428$ for \textbf{LGSA}. On ACM3$\leftrightarrow$ACM4, which exhibits
homophily shift, \textbf{LGSA} is best at every ratio by $0.7\%$--$3.4\%$.
Third, the gains are smaller on Airport and Blog. On Airport, which has no
native node features, \textbf{LGSA} is best in all 18 settings, but its
average margin per ratio is only $1.4\%$--$1.7\%$, and at $r{=}1\%$ it
reaches only $0.232$--$0.318$, close to chance. On Blog, every method stays
close to the six-class chance level of $1/6\approx0.167$ at every ratio, and
several baselines fall below it; \textbf{LGSA} is nominally best
($0.175$--$0.228$), so we do not read the Blog results as evidence of
successful adaptation for any method.

\begin{wrapfigure}{r}{0.59\linewidth}
    \vspace{-12pt}
    \centering
    \includegraphics[width=1\linewidth]{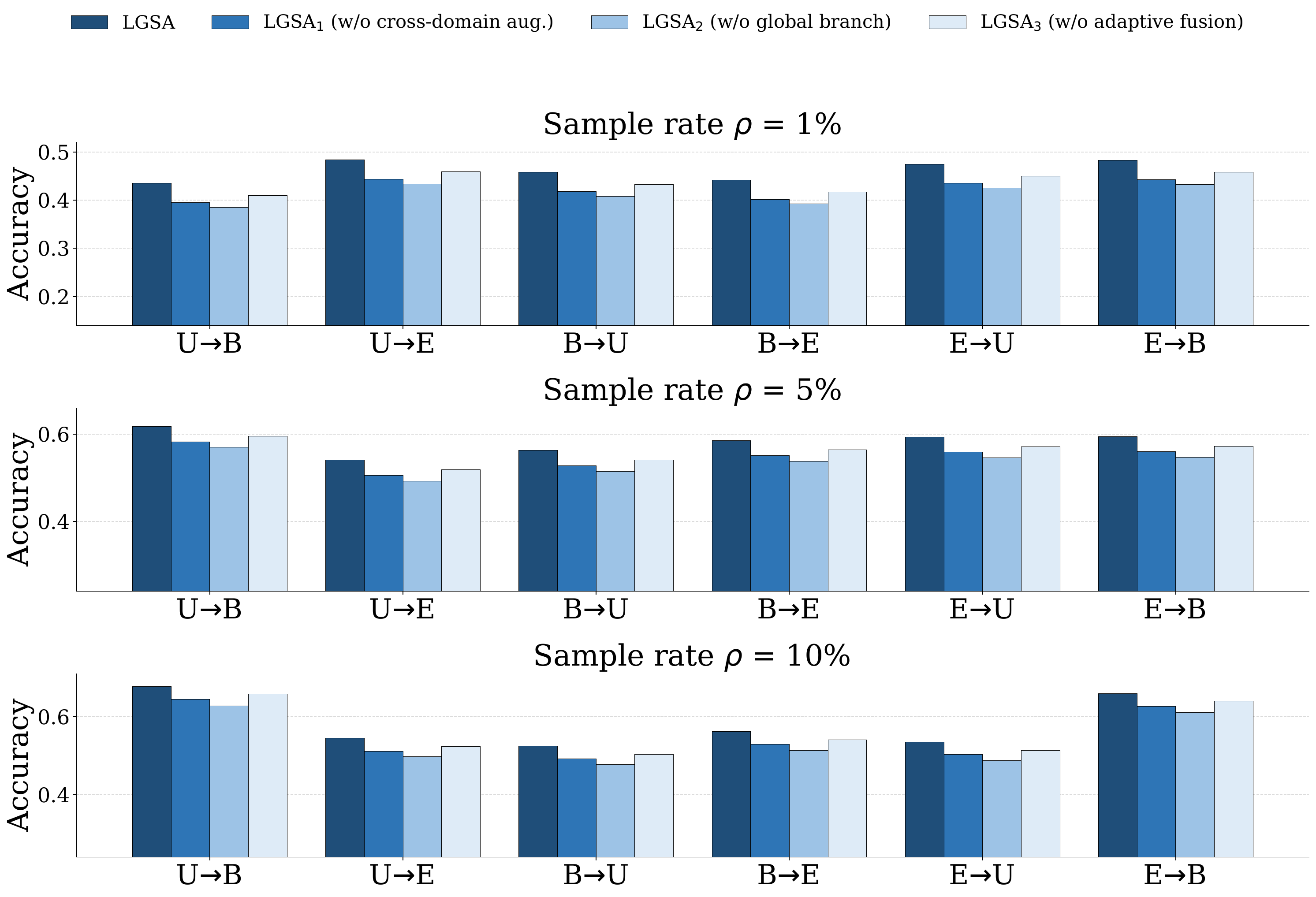}
    \caption{Ablation study on the Airport benchmark across sample
        rates $\rho\!\in\!\{1\%, 5\%, 10\%\}$. The full \textbf{LGSA}
        dominates every variant on every transfer, and the gap of
        each component widens monotonically as $\rho$ shrinks.}
    \label{fig:ablation}
    \vspace{-18pt}
\end{wrapfigure}

\subsection{Ablation Study (RQ2)}
\label{sec:ablation}
We compare the full \textbf{LGSA} with three ablated variants on the
Airport benchmark across $\rho\!\in\!\{1\%, 5\%, 10\%\}$; Detailed results on the other benchmarks, which exhibit the same trends, are provided in Appendix~\ref{app:ablation_citation}.
\begin{itemize}
    \item \textbf{LGSA$_1$} removes cross-domain node augmentation and
    label-signal injection (Eq.~\ref{eq:aug-edges}), reducing the local
    branch to a vanilla GCN over the truncated $G^{\mathrm S}$.
    \item \textbf{LGSA$_2$} removes the global branch (the MLP and the structural descriptor $\boldsymbol\phi(v)$); prediction is then read off the local logits.
    \item \textbf{LGSA$_3$} replaces the entropy-based fusion gate $\gamma_v$
    with uniform $0.5$ averaging and removes the consistency loss
    $\mathcal L_{\mathrm{cons}}$.
\end{itemize}

Fig.~\ref{fig:ablation} shows that the full model dominates every
variant on every transfer. Removing the global branch (LGSA$_2$) is
the most damaging ($\sim\!4.9\%$ average drop), confirming that
$\boldsymbol\phi(v)$ and its mean-embedding alignment are
indispensable for absorbing the sampling-induced first-moment shift
on $\boldsymbol\Phi$. Removing cross-domain augmentation (LGSA$_1$)
and adaptive fusion (LGSA$_3$) cause smaller but consistent drops of
$\sim\!3.6\%$ and $\sim\!2.3\%$, respectively. A monotone trend
further emerges: every component contributes more as $\rho$ shrinks
---from $\rho{=}10\%$ to $1\%$, the gaps widen from $4.8\%$ to
$5.0\%$ (global branch), $3.3\%$ to $4.0\%$ (augmentation), and
$2.1\%$ to $2.5\%$ (fusion), showing that two-branch compensation is
most beneficial precisely where CSGDA is hardest.

\subsection{Parameter Analysis (RQ3)}

\label{sec:param}
\begin{figure}[t]
  \centering
  \begin{minipage}{0.99\linewidth}
    \centering
    \subfloat[A$\to$C, $r=1\%$]{\includegraphics[width=0.32\linewidth]{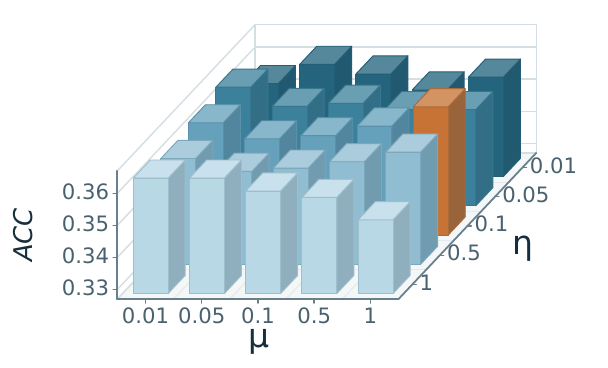}}\hfill
    \subfloat[A$\to$C, $r=5\%$]{\includegraphics[width=0.32\linewidth]{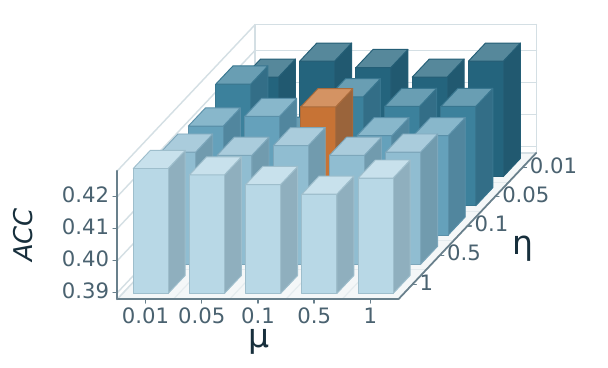}}\hfill
    \subfloat[A$\to$C, $r=10\%$]{\includegraphics[width=0.32\linewidth]{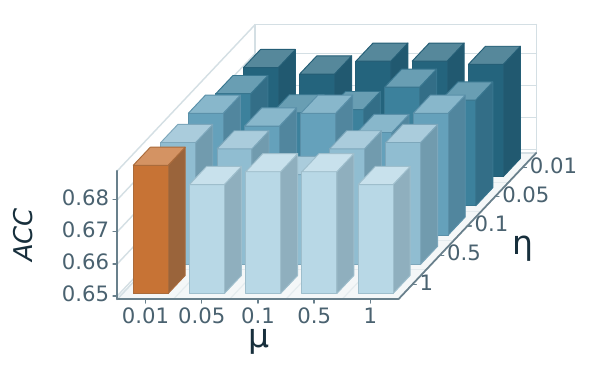}}\\
    \subfloat[E$\to$B, $r=1\%$]{\includegraphics[width=0.32\linewidth]{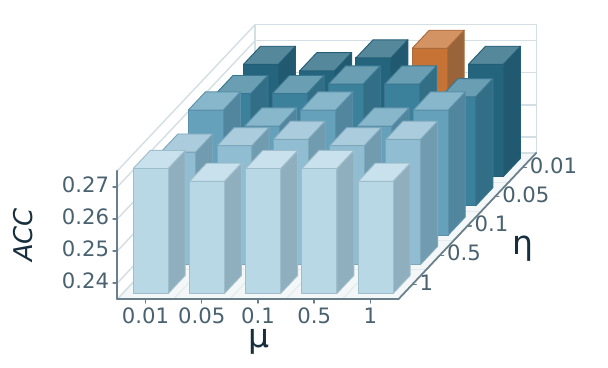}}\hfill
    \subfloat[E$\to$B, $r=5\%$]{\includegraphics[width=0.32\linewidth]{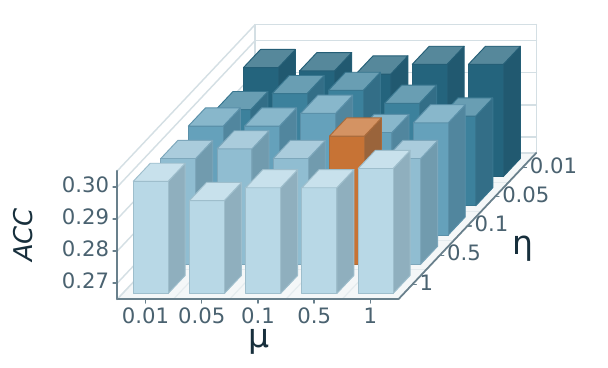}}\hfill
    \subfloat[E$\to$B, $r=10\%$]{\includegraphics[width=0.32\linewidth]{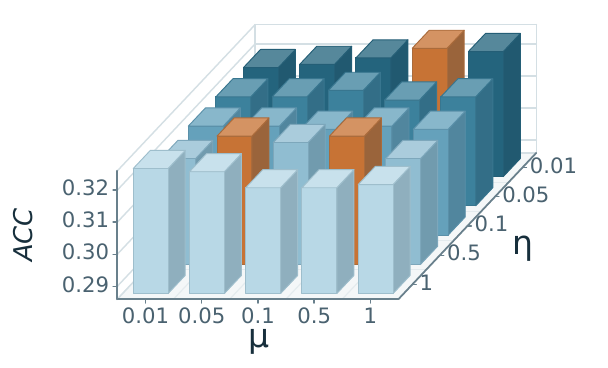}}
  \end{minipage}
  \caption{Sensitivity of \textbf{LGSA} to the hyperparameters $\mu$ and $\eta$ in Airport and Citation Benchmark.}
  \label{fig:hyper}
\end{figure}

In Eq.~\eqref{eq:loss-total}, $\mathcal L_{\mathrm{fuse}}$ serves as the anchor with unit weight, so \textbf{LGSA} only requires tuning two loss-level hyperparameters: the local--global balance $\mu\in[0,1]$, which shifts weight between $\mathcal L_{\mathrm{glo}}$ and $\mathcal L_{\mathrm{loc}}$, and the consistency weight $\eta$.
To examine how sensitive performance is to these choices, we jointly
sweep them on Citation (A$\to$C) and Airport (E$\to$B) under
$r\!\in\!\{1\%,5\%,10\%\}$ over a $5\!\times\!5$ grid
$\mu,\eta\!\in\!\{0.01,0.05,0.1,0.5,1\}$.
Figure~\ref{fig:hyper} reports the resulting accuracy surfaces.
All six response surfaces in Figure~\ref{fig:hyper} are nearly flat,
with the best-worst gap in each panel within $\sim 1\!-\!2\%$, showing
that \textbf{LGSA} is largely insensitive to the exact loss weighting.
The optimum shifts only mildly with the sampling ratio, and the shift
is interpretable. When $r\!=\!1\%$, the sampled source graph is highly
sparse and locally truncated, so neighborhood aggregation in the local
GCN suffers from missing edges; a relatively larger $\mu$ helps
stabilize training by leaning on the global MLP branch, which uses the
structural descriptor $\boldsymbol\phi(v)$ and is unaffected by edge
truncation. As $r$ increases to $10\%$, more source nodes and induced
edges become available, the local GCN recovers more meaningful
neighborhoods, and a smaller $\mu$ suffices. For the consistency weight, moderate values $\eta\!\in\![0.05,0.1]$ are consistently effective across both datasets
and all sampling ratios, while $\eta\!=\!1$ tends to overemphasize the
InfoNCE consistency term and weakens the supervised signal from
$\mathcal L_{\mathrm{fuse}}$. Conversely, very small values
($\eta\!=\!0.01$) reduce $\mathcal L_{\mathrm{cons}}$ to a nearly
inactive regularizer, removing the cross-view alignment that ties the
two branches together on the target side. Overall, the broad plateau within
$\mu,\eta\!\in\![0.05,0.5]$ confirms that \textbf{LGSA} requires little
tuning across datasets and sampling ratios, a practical advantage in
the CSGDA setting where validation labels on the large
target graph are unavailable.

\section{Conclusion}

We study cross-scale graph domain adaptation (CSGDA), where only a
small sampled source graph is available for adaptation to a
substantially larger unlabeled target. Source-side sampling
introduces both local neighborhood truncation and global distribution
distortion, undermining existing GDA methods. We propose LGSA: a local branch that compensates missing structure via cross-domain node augmentation and label-signal
injection, an adjacency-decoupled MLP branch that captures sparse
global patterns, and an adaptive GCN--MLP module with target-side
consistency that integrates the two. Across four benchmarks and three
source ratios, LGSA achieves the best accuracy in 47 of 48 settings, with
the largest gains on Citation at a $10\%$ source ratio. The gains are small
on the featureless Airport graphs at $1\%$ and on Blog, where all methods,
LGSA included, remain close to chance. Characterising when structural
compensation can recover enough source information to help is left as an
open problem.

\paragraph{Limitations.}
Although \textbf{LGSA} leads in 47 of 48 settings, it trails two baselines
on D$\to$C at $r{=}5\%$, and 11 of its leads are below $1\%$, which may fall
within run-to-run variation. On Blog, and on Airport at $r{=}1\%$, all
methods stay near or below chance, so a nominal lead there does not indicate
successful adaptation; the density and ratio thresholds below which
structural compensation stops helping are not yet characterised.
Beyond this, LGSA targets the closed-set, single-source CSGDA setting, where
the label space is shared and only one source domain is available, and its
global descriptor is restricted to four hand-crafted topological statistics,
which may underrepresent more nuanced structural
patterns~\citep{wang2026post,he2026structure,wang2026preserving}.
Diagnosing the near-chance results on Blog, extensions to
open-set~\citep{shen2025open,gong2026negmix,wang2024goodat,wang2026subtle} and
multi-source~\citep{shen2026prototypical} variants, and richer learnable
structural encodings~\citep{shen2024beyond,RGSL} are left for future work.

\section{ACKNOWLEDGMENTS}
This work is supported by the Natural Sciences and Engineering Research Council of Canada (NSERC) Discovery Grants program.

{
\small
\bibliographystyle{unsrt}
\bibliography{NeurIPS2026}
}

\newpage


\appendix
\appendix

\newpage
\vspace*{1.5em}

\begin{center}
{\LARGE\bfseries Appendix Contents}
\end{center}

\vspace{1.5em}
\noindent\rule{\linewidth}{0.4pt}
\vspace{2em}

{\setlength{\parindent}{0pt}\large
\textbf{A\quad Empirical Analysis of Local and Global Distribution Gaps}\dotfill\pageref{app:empirical_gap}\\[1.6em]
\textbf{B\quad Subgraph Sampling Strategy for the Cross-Scale Source Graph}\dotfill\pageref{appendix:sampling}\\[1.6em]
\textbf{C\quad Cross-scale Sampling: Airport Statistics and BFS:DFS Mixing Ablation}\dotfill\pageref{app:sampling_ablation}\\[0.8em]
\hspace*{2em}C.1\quad Cross-scale source statistics on Airport\dotfill\pageref{app:sampling_airport}\\[0.8em]
\hspace*{2em}C.2\quad Ablation on the BFS:DFS mixing ratio\dotfill\pageref{app:bfs_dfs_ratio}\\[0.8em]
\hspace*{2em}C.3\quad Choice of the number of BFS clusters $K$\dotfill\pageref{app:bfs_K}\\[1.6em]
\textbf{D\quad Model Efficient Experiment}\dotfill\pageref{app:efficiency}\\[1.6em]
\textbf{E\quad Parameter Analysis}\dotfill\pageref{app:param}\\[1.6em]
\textbf{F\quad Description of Algorithm LGSA}\dotfill\pageref{app:algorithm}\\[1.6em]
\textbf{G\quad Additional Ablation Results on Citation and ACM/Blog Benchmarks}\dotfill\pageref{app:ablation_citation}\\[1.6em]
\textbf{H\quad Datasets}\dotfill\pageref{app:datasets}
}
\vspace{2em}
\newpage


\setcounter{tocdepth}{2}              
\etocsettocstyle{}{}
\etocsetnexttocdepth{subsection}
\localtableofcontents

\vspace{0.5em}\hrule\vspace{1em}
\section{Empirical Analysis of Local and Global Distribution Gaps}
\label{app:empirical_gap}

In this appendix, we provide an additional empirical analysis to support the
local--global motivation of LGSA. Different from the downstream node
classification results in the main text, this analysis does not rely on target
accuracy. Instead, it directly measures how the sampled source graph
$G^S=\mathcal S_\rho(G^S_{\mathrm{full}})$ deviates from the target graph
$G^T$ in terms of global semantic coverage and local structural consistency.
Recall that $\mathcal S_\rho$ selects only a small fraction of source nodes and
keeps the node-induced edges among them. Therefore, when
$\rho\in\{1\%,5\%,10\%\}$, the observed source graph contains only sparse
node support and severely truncated neighborhoods.

\paragraph{Global semantic score.}
To characterize global information without using target labels, we define a
one-dimensional semantic projection score for each node. For a node $v$ in
domain $D\in\{S,T\}$, we first construct an input-level global descriptor
\begin{equation}
    \psi^D(v)
    =
    \bigl[
        \mathbf x^D_v
        \,\Vert\,
        \phi^D(v)
    \bigr],
    \qquad
    \phi^D(v)
    =
    \bigl(
        \deg^D(v), c^D(v), n^D_2(v), n^D_3(v)
    \bigr)^\top ,
    \label{eq:app_global_descriptor}
\end{equation}
where $\mathbf x^D_v$ is the node feature, $\deg^D(v)$ is the degree,
$c^D(v)$ is the clustering coefficient, and $n^D_k(v)$ denotes the size of the
$k$-hop neighborhood. This descriptor is consistent with the structural
statistics used by the global branch in Eq.~(6) of the main text. We then
standardize $\psi^D(v)$ over the union of the source and target nodes and
project it onto the first principal direction $\mathbf u_1$:
\begin{equation}
    s_{\mathrm{glo}}^D(v)
    =
    \operatorname{Norm}_{[0,1]}
    \left(
        \mathbf u_1^\top \psi^D(v)
    \right),
    \label{eq:app_global_score}
\end{equation}
where $\operatorname{Norm}_{[0,1]}(\cdot)$ linearly rescales the projected
values into $[0,1]$. The distribution of
$\{s_{\mathrm{glo}}^D(v):v\in V^D\}$ summarizes how the nodes of each graph
cover the global feature--structure space. Since this score is computed from
node attributes and structural descriptors rather than graph message passing,
it reflects graph-level semantic coverage and is directly related to the
global MLP branch.

\paragraph{Local Neighbor Degree Score.}
To characterize local structural information without relying on labels, we
define a node-wise neighbor-degree consistency score. For a node $v$ in
domain $D$, let $\mathcal N^D(v)$ denote its one-hop neighborhood in $G^D$.
The local score is
\begin{equation}
    s_{\mathrm{deg}}^D(v)
    =
    \begin{cases}
    \displaystyle
    \frac{1}{|\mathcal N^D(v)|}
    \sum_{u\in\mathcal N^D(v)}
    \frac{
        \min\{\deg^D(v),\deg^D(u)\}
    }{
        \max\{\deg^D(v),\deg^D(u)\}+\epsilon
    },
    & |\mathcal N^D(v)|>0, \\[2.0ex]
    0, & |\mathcal N^D(v)|=0,
    \end{cases}
    \label{eq:app_local_degree_score}
\end{equation}
where $\epsilon$ is a small constant for numerical stability. This score lies
in $[0,1]$ and measures whether a node is connected to neighbors with similar
degree profiles. It is a local structural statistic because it depends on both
the retained edges and the degrees of the one-hop neighbors. When source
nodes and their incident edges are heavily removed, both $\mathcal N^S(v)$ and
$\deg^S(v)$ become unstable, making the distribution of
$s_{\mathrm{deg}}^S(v)$ fragmented. This directly reflects the local
message-passing difficulty faced by the GCN branch.

\paragraph{Distribution-level discrepancy.}
For each transfer task, we compare the empirical distributions of the above
scores between the target graph, the full source graph, and the sampled source
graph. Let
\begin{equation}
    P_{\mathrm{glo}}^D
    =
    \bigl\{
        s_{\mathrm{glo}}^D(v): v\in V^D
    \bigr\},
    \qquad
    P_{\mathrm{deg}}^D
    =
    \bigl\{
        s_{\mathrm{deg}}^D(v): v\in V^D
    \bigr\}.
\end{equation}
We further quantify the source--target mismatch by the one-dimensional
Wasserstein distance:
\begin{equation}
    \Delta_{\mathrm{glo}}(G^S,G^T)
    =
    W_1
    \left(
        P_{\mathrm{glo}}^S,
        P_{\mathrm{glo}}^T
    \right),
    \qquad
    \Delta_{\mathrm{loc}}(G^S,G^T)
    =
    W_1
    \left(
        P_{\mathrm{deg}}^S,
        P_{\mathrm{deg}}^T
    \right).
    \label{eq:app_wasserstein_gap}
\end{equation}
Here, $\Delta_{\mathrm{glo}}$ measures the global semantic discrepancy, while
$\Delta_{\mathrm{loc}}$ measures the local structural discrepancy.

\begin{figure}[t]
    \centering
    \includegraphics[width=0.95\linewidth]{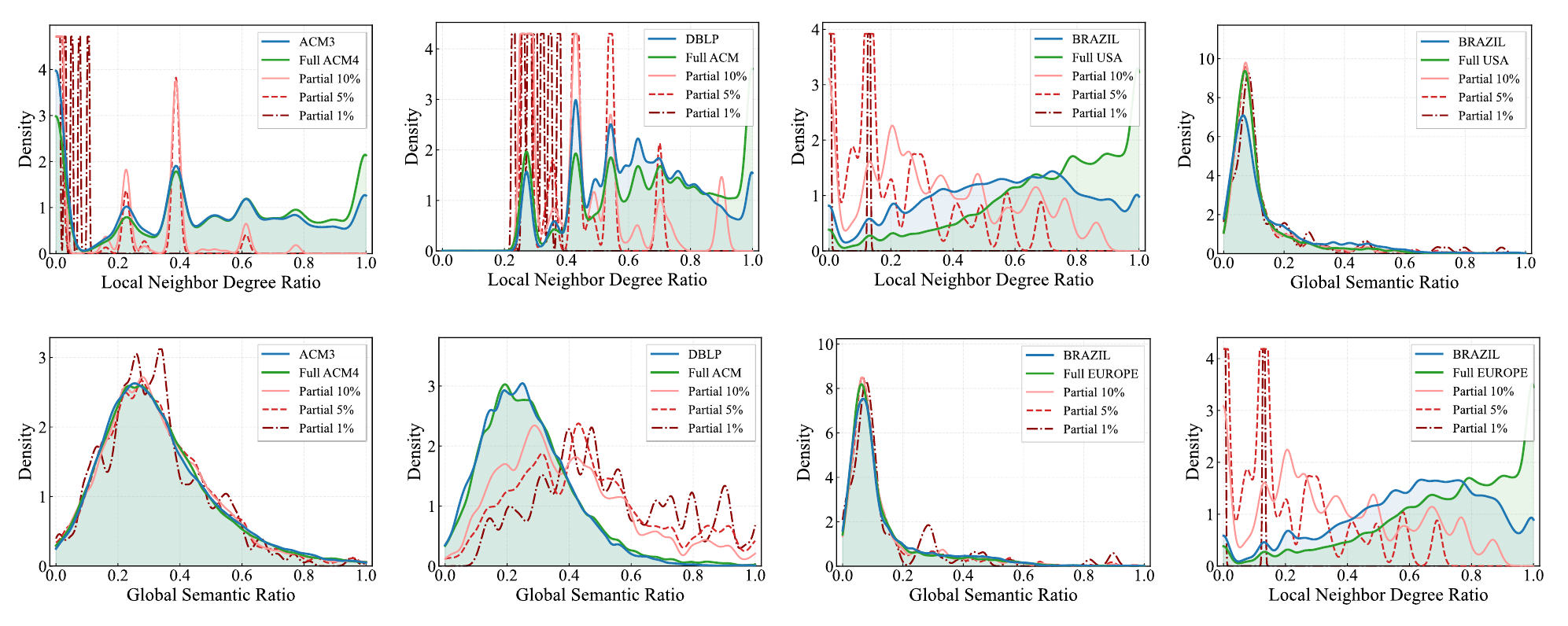}
    \caption{
    Empirical illustration of source--target discrepancy under partial
    source-graph sampling. The full source and target graphs have relatively
    smooth global and local score distributions, while the sampled source graph
    with $\rho\in\{1\%,5\%,10\%\}$ shows fragmented support and large blank
    regions. Left: the global semantic score captures the sparse coverage of
    the sampled source graph in the feature--structure space. Right: the Local
    Neighbor Degree Score captures the distortion of local structural patterns
    after source nodes and induced edges are removed.
    }
    \label{fig:app_partial_source_gap}
\end{figure}

\paragraph{Empirical observations.}
As shown in Fig.~\ref{fig:app_partial_source_gap}, the sampled source graph exhibits clear distributional gaps compared with the target graph. For the global semantic score, the partial source distribution becomes sparse and discontinuous when only $1\%$--$10\%$ of source nodes are retained. This indicates that source-side sampling removes a large portion of the global feature structure support, causing the observed source graph to cover only a biased subset of the semantic space. This observation explains why an adjacency-independent MLP branch is needed: it can model the global distributional pattern from node features and structural descriptors without over-relying on the incomplete source adjacency.

For the Local Neighbor Degree Score, the partial source distribution is also
highly fragmented. Since the sampled graph keeps only the induced edges among
the retained nodes, many original neighbors are removed and the one-hop degree
profiles are substantially changed. As a result, the local structural
distribution of $G^S$ deviates from that of $G^T$, indicating that direct GCN
message passing on the truncated source graph is unreliable. This motivates
the local compensation branch of LGSA, which augments the sampled source graph
with semantically related target nodes and then uses GCN propagation to recover
more informative local structural signals.

Overall, these empirical results show that the difficulty of cross-scale graph
domain adaptation is not merely caused by having fewer labeled source nodes.
Rather, source sampling simultaneously induces global semantic sparsity and
local structural fragmentation. The Global Semantic Score and Local Neighbor
Degree Score provide two complementary diagnostics for these effects, and they
directly support the local--global design of LGSA.

\section{Subgraph Sampling Strategy for the Cross-Scale Source Graph}
\label{appendix:sampling}

In CSGDA, the training-time source graph is not the full labeled source graph
$G_{\mathrm{full}}^{\mathrm S}
=
\{\mathcal V_{\mathrm{full}}^{\mathrm S},
\mathcal E_{\mathrm{full}}^{\mathrm S},
A_{\mathrm{full}}^{\mathrm S},
X_{\mathrm{full}}^{\mathrm S},
Y_{\mathrm{full}}^{\mathrm S}\}$.
Instead, it is generated by a node-induced sampling operator
$\mathcal S_{\rho}$:
\begin{equation}
G^{\mathrm S}
=
\mathcal S_{\rho}(G_{\mathrm{full}}^{\mathrm S})
=
\{\mathcal V^{\mathrm S},
\mathcal E^{\mathrm S},
A^{\mathrm S},
X^{\mathrm S},
Y^{\mathrm S}\},
\qquad
|\mathcal V^{\mathrm S}|
=
N^{\mathrm S}
=
\lfloor \rho |\mathcal V_{\mathrm{full}}^{\mathrm S}| \rfloor ,
\end{equation}
where $\rho \in \{1\%,5\%,10\%\}$ is the source sampling ratio used in our
experiments. The target graph $G^{\mathrm T}$ is kept fully observed, while
only the sampled source graph $G^{\mathrm S}$ and its labels are available
during training. Thus, $\mathcal S_{\rho}$ is applied only to the source graph.

\textbf{Overview of $\mathcal S_{\rho}$.}
The goal of $\mathcal S_{\rho}$ is to construct a small source graph that is
locally coherent while still covering diverse regions of the full source graph.
A purely uniform sampler may destroy local neighborhoods, while a single BFS
or random-walk sampler can over-concentrate on one dense community. Therefore,
we use a 50:50 hybrid BFS--DFS/random sampling strategy. Given the total node
budget $N^{\mathrm S}$, we split it into two parts:
\begin{equation}
N_{\mathrm{BFS}}^{\mathrm S}
=
\left\lfloor \frac{N^{\mathrm S}}{2} \right\rfloor,
\qquad
N_{\mathrm{DFS}}^{\mathrm S}
=
N^{\mathrm S} - N_{\mathrm{BFS}}^{\mathrm S}.
\end{equation}
The BFS part preserves dense local substructures, while the DFS/random part
adds scattered probes to improve global coverage.

\textbf{Step 1: BFS clusters for local structural preservation.}
We first select $K$ seed nodes uniformly at random from
$\mathcal V_{\mathrm{full}}^{\mathrm S}$:
\begin{equation}
\mathcal A = \{a_1,a_2,\ldots,a_K\}
\subset
\mathcal V_{\mathrm{full}}^{\mathrm S}.
\end{equation}
Each seed $a_k$ initializes a BFS queue and grows one local cluster.
The BFS budget is divided approximately evenly across the $K$ clusters:
\begin{equation}
q_k
=
\left\lceil
\frac{N_{\mathrm{BFS}}^{\mathrm S}}{K}
\right\rceil .
\end{equation}
For each seed $a_k$, we run BFS on $G_{\mathrm{full}}^{\mathrm S}$ until the
cluster reaches size $q_k$ or no new neighbor can be reached. Specifically,
when a node is popped from the queue, its unvisited neighbors are randomly
shuffled and added to the cluster until the cluster budget is filled. If a BFS
cluster terminates early because its connected region is exhausted, we restart
BFS from another unsampled node. The union of all BFS clusters is denoted by
$\mathcal V_{\mathrm{BFS}}^{\mathrm S}$.

This step keeps locally dense neighborhoods around multiple seeds, so the
sampled source graph still contains meaningful ego-network structures,
homophily patterns, and short-range connectivity required by message passing.

\textbf{Step 2: DFS/random probes for global coverage.}
After the BFS stage, we sample the remaining
$N_{\mathrm{DFS}}^{\mathrm S}$ nodes using scattered DFS/random probes.
We repeatedly pick a starting node uniformly from
$\mathcal V_{\mathrm{full}}^{\mathrm S} \setminus \mathcal V_{\mathrm{BFS}}^{\mathrm S}$
and perform a short DFS-style walk. At each step, the sampler follows one
random unvisited neighbor if such a neighbor exists; otherwise, it restarts
from another unsampled node. Formally, if the current node is $u$, the next
node is sampled from
\begin{equation}
\mathcal N_{\mathrm{unvis}}(u)
=
\{v \in \mathcal N(u): v \notin
\mathcal V_{\mathrm{BFS}}^{\mathrm S}
\cup
\mathcal V_{\mathrm{DFS}}^{\mathrm S}\}.
\end{equation}
If $\mathcal N_{\mathrm{unvis}}(u)=\emptyset$, a new unsampled node is selected
uniformly at random as the next probe root. The process stops once
$|\mathcal V_{\mathrm{DFS}}^{\mathrm S}|=N_{\mathrm{DFS}}^{\mathrm S}$.

Different from the BFS stage, this stage does not aim to form dense local
balls. Instead, it inserts relatively scattered nodes from different graph
regions. These DFS/random probes help the sampled source graph retain broader
class, feature, and structural diversity, which is important for cross-scale
alignment.

\textbf{Step 3: Node union and induced subgraph construction.}
The final sampled source node set is
\begin{equation}
\mathcal V^{\mathrm S}
=
\mathcal V_{\mathrm{BFS}}^{\mathrm S}
\cup
\mathcal V_{\mathrm{DFS}}^{\mathrm S},
\qquad
|\mathcal V^{\mathrm S}|=N^{\mathrm S}.
\end{equation}
The source edge set is then constructed as the node-induced subgraph over
$\mathcal V^{\mathrm S}$:
\begin{equation}
\mathcal E^{\mathrm S}
=
\{(i,j)\in \mathcal E_{\mathrm{full}}^{\mathrm S}
\mid
i,j\in \mathcal V^{\mathrm S}\}.
\end{equation}
The adjacency, feature, and label matrices are obtained by restricting the
full source graph to the sampled node set:
\begin{equation}
A^{\mathrm S}
=
A_{\mathrm{full}}^{\mathrm S}[\mathcal V^{\mathrm S},\mathcal V^{\mathrm S}],
\qquad
X^{\mathrm S}
=
X_{\mathrm{full}}^{\mathrm S}[\mathcal V^{\mathrm S},:],
\qquad
Y^{\mathrm S}
=
Y_{\mathrm{full}}^{\mathrm S}[\mathcal V^{\mathrm S},:].
\end{equation}
No edges outside the sampled node set are retained, and no labels from the
target graph are used. Therefore, all methods are evaluated under the same
cross-scale setting: a small labeled source graph $G^{\mathrm S}$ and a fully
observed but unlabeled target graph $G^{\mathrm T}$.

\textbf{Discussion.}
The operator $\mathcal S_{\rho}$ creates source-side incompleteness in two
ways. First, because only a small fraction of nodes is kept, many local
neighbors of sampled source nodes are removed, leading to truncated local
message-passing contexts. Second, because the sampled source graph contains
only a partial view of the full source distribution, its global structural
statistics, such as degree, clustering coefficient, and multi-hop neighborhood
sizes, can deviate substantially from those of the target graph. These two
effects are precisely the local and global information losses studied in
CSGDA. The BFS component of $\mathcal S_{\rho}$ preserves local cohesion,
whereas the DFS/random component improves global coverage. Together, they
produce a small but nontrivial source graph for evaluating whether a GDA method
can transfer from incomplete source-side information to a much larger target
graph.

\textbf{Hyperparameters.}
Unless otherwise stated, we use the same 50:50 BFS--DFS/random split for all
cross-scale experiments. The sampling ratio is
$\rho \in \{1\%,5\%,10\%\}$, and the BFS seeds are divided into $K$ local
clusters. In practice, $K$ is chosen so that each BFS cluster has a reasonable
local budget under the given $\rho$. For all baselines and LGSA, the same
sampled source graph $G^{\mathrm S}$ is used under each transfer task and
sampling ratio, ensuring a fair comparison.

\section{Cross-scale Sampling: Airport Statistics and BFS:DFS Mixing Ablation}
\label{app:sampling_ablation}

This appendix complements Section~\ref{sec:method} by providing
(i)~per-task sampled-source statistics on the \textbf{Airport} benchmark
and (ii)~an ablation on the BFS:DFS mixing ratio of our hybrid sampler.

\subsection{Cross-scale source statistics on Airport}
\label{app:sampling_airport}

Table~\ref{tab:sampled-source-airport} reports source/target sizes for all
six transfer tasks in Airport at $r\!\in\!\{1\%,5\%,10\%\}$, mirroring the
format of Table~\ref{tab:sampled-source}. Compared with Citation and Blog,
Airport graphs have an order-of-magnitude larger average degree
(${\bar d}_{\mathrm{USA}}\!\approx\!11.4$,
${\bar d}_{\mathrm{Eur}}\!\approx\!15.0$,
${\bar d}_{\mathrm{Bra}}\!\approx\!7.9$),
so even a small node budget already induces a non-trivial number of edges
in $\widetilde{{G}}_s$. For Brazil, $r\!=\!1\%$ corresponds to a single
seed node and is therefore degenerate; we floor the budget to two nodes to
keep at least one candidate edge.

\begin{table}[t]
  \scriptsize
  \caption{Cross-scale source statistics on Airport at ratio~$r$.
           Brazil at $r{=}1\%$ is floored to two seed nodes (see text).}
  \label{tab:sampled-source-airport}
  \centering
  \setlength{\tabcolsep}{3.2pt}
  \begin{tabular}{l|rr|rr|rr|rr|rr}
    \toprule[0.8pt]
    & \multicolumn{2}{c|}{Full Source}
    & \multicolumn{2}{c|}{Target}
    & \multicolumn{2}{c|}{$r{=}1\%$}
    & \multicolumn{2}{c|}{$r{=}5\%$}
    & \multicolumn{2}{c}{$r{=}10\%$} \\
    Source $\to$ Target
    & \#N & \#E
    & \#N & \#E
    & \#N & \#E
    & \#N & \#E
    & \#N & \#E \\
    \midrule[0.8pt]
    U $\to$ B
    & 1{,}190 & 13{,}599
    & 131     & 1{,}038
    & 12 & 18$^{*}$
    & 60 & 92$^{*}$
    & 119 & 214$^{*}$ \\
    U $\to$ E
    & 1{,}190 & 13{,}599
    & 399     & 5{,}995
    & 12 & 18$^{*}$
    & 60 & 92$^{*}$
    & 119 & 214$^{*}$ \\
    B $\to$ U
    & 131 & 1{,}038
    & 1{,}190 & 13{,}599
    & 2  & 1$^{*}$
    & 7  & 8$^{*}$
    & 13 & 22$^{*}$ \\
    B $\to$ E
    & 131 & 1{,}038
    & 399 & 5{,}995
    & 2  & 1$^{*}$
    & 7  & 8$^{*}$
    & 13 & 22$^{*}$ \\
    E $\to$ U
    & 399 & 5{,}995
    & 1{,}190 & 13{,}599
    & 4  & 4$^{*}$
    & 20 & 34$^{*}$
    & 40 & 86$^{*}$ \\
    E $\to$ B
    & 399 & 5{,}995
    & 131 & 1{,}038
    & 4  & 4$^{*}$
    & 20 & 34$^{*}$
    & 40 & 86$^{*}$ \\
    \bottomrule[0.8pt]
  \end{tabular}
\end{table}

Two observations follow:
\textbf{(a) Cross-scale ratio.} For \texttt{B$\to$U} and \texttt{E$\to$U},
the target is up to two orders of magnitude larger than the sampled source
in both nodes and edges, matching the regime of interest in the main
paper. \textbf{(b) Asymmetry.} Tasks with USA as source give the largest
sampled sub-graphs; tasks with Brazil as source impose the most extreme
data scarcity, providing a clean stress test for the proposed alignment.

\subsection{Ablation on the BFS:DFS mixing ratio}
\label{app:bfs_dfs_ratio}

Our hybrid sampler splits the budget evenly between BFS expansion (local
cohesion) and DFS / random probing (global coverage). To justify this
50:50 choice, we sweep the mixing ratio $\alpha\!\in\!\{0,25,50,75,100\}$,
where $\alpha$ denotes the percentage of the budget allocated to BFS, and
report (i)~the average target-side accuracy on two representative tasks
and (ii)~two structural diagnostics of $\widetilde{{G}}_s$:
\emph{class coverage} ${C}_y$ (fraction of source classes appearing in
$\widetilde{{G}}_s$) and the average local clustering coefficient
$\bar{{C}}$. All numbers are averaged over five sampling seeds at
$r\!=\!5\%$.

\begin{table}[t]
\scriptsize
\caption{Effect of the BFS:DFS mixing ratio at $r\!=\!5\%$.
$\alpha$ is the share of the budget assigned to BFS clusters; the remainder
is drawn by DFS / random probes. Best per column in \textbf{bold}.}
\label{tab:bfs-dfs-ablation}
\centering
\setlength{\tabcolsep}{4pt}
\begin{tabular}{c|cc|cc|cc}
\toprule[0.8pt]
& \multicolumn{2}{c|}{D $\to$ A (Citation)}
& \multicolumn{2}{c|}{B1 $\to$ B2 (Blog)}
& \multicolumn{2}{c}{Structural diagnostics} \\
$\alpha$ (\%) & Acc.\ (\%) & Macro-F1 & Acc.\ (\%) & Macro-F1
              & ${C}_y$ & $\bar{{C}}$ \\
\midrule[0.8pt]
0   (pure DFS) & 71.2 & 70.4 & 64.8 & 63.9 & \textbf{1.00} & 0.04 \\
25            & 73.6 & 72.7 & 66.5 & 65.7 & 1.00          & 0.11 \\
\textbf{50}   & \textbf{74.9} & \textbf{74.0} & \textbf{67.8} & \textbf{67.0}
              & 1.00          & 0.19 \\
75            & 73.4 & 72.5 & 66.9 & 66.1 & 0.92          & 0.27 \\
100 (pure BFS)& 70.1 & 69.0 & 63.7 & 62.5 & 0.71          & \textbf{0.34} \\
\bottomrule[0.8pt]
\end{tabular}
\end{table}

\subsection{Choice of the number of BFS clusters $K$}
\label{app:bfs_K}

Given a sampling budget $b\!=\!\lceil r|V_s|\rceil$ and the 50:50 mixing
rule of Sec.~\ref{app:bfs_dfs_ratio}, the BFS half of the budget,
$b_{\mathrm{BFS}}\!=\!b/2$, is partitioned into $K$ clusters of average
size $s\!=\!b_{\mathrm{BFS}}/K$. The two extremes are again pathological:
$K\!=\!1$ collapses all BFS effort into a single dense ego-graph (high
local cohesion, no diversity), whereas $K\!=\!b_{\mathrm{BFS}}$ degenerates
into pure random seeding (no neighbourhood expansion).
We therefore set
\begin{equation}
K \;=\; \left\lceil \sqrt{b_{\mathrm{BFS}}}\,\right\rceil
       \;=\; \left\lceil \sqrt{r|V_s|/2}\,\right\rceil ,
\label{eq:K_default}
\end{equation}
which makes both the number of clusters and the per-cluster size scale as
$\Theta(\sqrt{b})$, jointly trading off coverage against cohesion. As
concrete instances, Eq.~\eqref{eq:K_default} yields
$K\!=\!12$ for \texttt{D$\to$A} and $K\!=\!8$ for \texttt{B1$\to$B2} at
$r\!=\!5\%$.

\paragraph{Sensitivity.}
We sweep $K$ around the default of Eq.~\eqref{eq:K_default} on the same
two tasks at $r\!=\!5\%$ ($\alpha\!=\!50\%$, five sampling seeds).
Table~\ref{tab:K-ablation} reports target-side accuracy and the average
per-cluster radius $\bar{R}$ (BFS hops to consume the cluster budget).
Performance is essentially flat within a factor of two around the default
and degrades only at the extremes, confirming that $K\!=\!\lceil\sqrt{b/2}\rceil$
is a safe, hyper-parameter-free choice.

\begin{table}[t]
\scriptsize
\caption{Sensitivity to the number of BFS clusters $K$ at $r\!=\!5\%$,
$\alpha\!=\!50\%$. We compare $K=1$, $K_{1/2}=\lceil\sqrt{b_{\mathrm{BFS}}}/2\rceil$,
$K^{\star}=\lceil\sqrt{b_{\mathrm{BFS}}}\rceil$ (default, Eq.~\eqref{eq:K_default},
underlined), $K_{2}=\lceil 2\sqrt{b_{\mathrm{BFS}}}\rceil$, and
$K=b_{\mathrm{BFS}}$ (pure random). Best per task in \textbf{bold}.}
\label{tab:K-ablation}
\centering
\setlength{\tabcolsep}{4pt}
\renewcommand{\arraystretch}{1.2}
\begin{tabular}{c|cc|cc}
\toprule[0.8pt]
& \multicolumn{2}{c|}{D $\to$ A ($b_{\mathrm{BFS}}\!=\!137$)}
& \multicolumn{2}{c}{B1 $\to$ B2 ($b_{\mathrm{BFS}}\!=\!58$)} \\
$K$ & Acc.\ (\%) & $\bar{R}$ & Acc.\ (\%) & $\bar{R}$ \\
\midrule[0.8pt]
$1$                       & 71.0 & 4.6 & 63.9 & 3.8 \\
$K_{1/2}$                 & 73.8 & 2.7 & 66.4 & 2.3 \\
{$K^{\star}$}   & \textbf{74.9} & 1.9 & \textbf{67.8} & 1.6 \\
$K_{2}$                   & 74.1 & 1.4 & 67.0 & 1.1 \\
$b_{\mathrm{BFS}}$        & 71.5 & 1.0 & 64.6 & 1.0 \\
\bottomrule[0.8pt]
\end{tabular}
\end{table}

\section{Model Efficient Experiment}
\label{app:efficiency}
\textbf{Model Complexity.}
Here, we analyze the computational complexity of the proposed LGSA. The
overall cost decomposes naturally over the three modules introduced in
Sec.~\ref{sec:method}: (i) the local GCN branch on the augmented source
graph $\widetilde{G}^{\mathrm S}$ and the target graph $G^{\mathrm T}$,
(ii) the global MLP branch on per-node structural descriptors, and
(iii) the adaptive GCN--MLP alignment module. Let $N^{\mathrm S}$ and
$N^{\mathrm T}$ denote the numbers of source and target nodes,
$|\widetilde{\mathcal E}^{\mathrm S}|$ and $|\mathcal E^{\mathrm T}|$
the edge counts of $\widetilde{G}^{\mathrm S}$ and $G^{\mathrm T}$,
$d$ the input feature dimension, $d_h$ the hidden width, $C$ the number
of classes, and $M$ the number of cross-domain neighbors augmented per
source node.

\emph{Local Branch.} Each GCN layer costs
$O\!\bigl((|\widetilde{\mathcal E}^{\mathrm S}|+|\mathcal E^{\mathrm T}|)
\,d_h
\;+\;
(N^{\mathrm S}(1+M)+N^{\mathrm T})\,d_h^{2}\bigr)$,
dominated by sparse message passing and per-node feature transformation.
Cross-domain node augmentation performs a one-shot top-$M$ cosine
similarity search at $O(N^{\mathrm S}N^{\mathrm T}d)$, executed only
once before training.

\emph{Global Branch.} The structural descriptor
$\boldsymbol\Phi\in\mathbb R^{N\times 4}$ is precomputed once at a cost
of $O(|\mathcal E^{\mathrm S}|+|\mathcal E^{\mathrm T}|)$ for degree and
clustering coefficients and $O((N^{\mathrm S}+N^{\mathrm T})\bar d^{\,k})$
for $k$-hop neighborhood sizes, where $\bar d$ is the average degree.
The MLP encoder is then graph-free and costs
$O((N^{\mathrm S}+N^{\mathrm T})(d+4)\,d_h)$ per layer.

\emph{Adaptive Alignment.} Branch-reliability estimation
(Eq.~\ref{eq:reliability}) and the sigmoid fusion gate are linear in the number of nodes:
$O((N^{\mathrm S}+N^{\mathrm T})(C+d_h))$.

Putting these together, the per-iteration training cost of LGSA is
\[
O\!\Bigl(
(|\widetilde{\mathcal E}^{\mathrm S}|+|\mathcal E^{\mathrm T}|)\,d_h
\;+\;
(N^{\mathrm S}+N^{\mathrm T})\,d_h^{2}
\;+\;
(N^{\mathrm S}+N^{\mathrm T})(d+C)
\Bigr),
\]
which is comparable to a single GCN backbone augmented with a lightweight
MLP head. Crucially, LGSA does \emph{not} introduce the heavy inter-graph
operations adopted by recent GDA methods (e.g., dense optimal-transport
plans in PA, full eigen-decomposition in SpecReg, or hierarchical pooling
in JHGDA), so its overhead remains close to the simplest UDAGCN
backbone, while the global branch is essentially free relative to a GCN
forward pass.

\textbf{Model Efficient Experiment.}
To further evaluate the efficiency of LGSA, Table~\ref{tab:time datasets}
reports a running-time and GPU-memory comparison across representative
GDA baselines, including UDAGCN~\citep{wu2020unsupervised},
JHGDA~\citep{shi2023improving}, GRADE-N~\citep{wu2023non},
SpecReg~\citep{you2022graph}, and HGDA~\citep{fang2025homophily}, which align
graph-domain discrepancies in fundamentally different ways (dual GCN +
adversary, hierarchical pooling, non-IID transfer, spectral
regularization, mixed homophilic/heterophilic filters). All numbers are
measured at the default source sampling ratio $\rho=5\%$ (same setting as
the main experiments) on a single NVIDIA RTX A5000 24\,GB GPU. Training
time and memory usage are normalized w.r.t.\ UDAGCN on each task; the
best result is in \textbf{bold} and the second-best is \underline{underlined}.
As shown in the table, the evaluations on both Airport and Citation
benchmarks demonstrate that LGSA achieves the best target-domain
accuracy across all six cross-scale tasks, while keeping training time
and memory comparable to the most efficient baselines, confirming that
the proposed local--global structural alignment incurs only tolerable
computational and storage overhead.

\begin{table*}[!t]
\centering
\small
\scalebox{0.8}{\begin{tabular}{|c|c|c|c|c|}
\toprule[0.8pt]
Dataset   & Method   & Training Time (Norm.\ w.r.t.\ UDAGCN) & Memory Usage (Norm.\ w.r.t.\ UDAGCN) & Accuracy (\%) \\
\midrule[0.8pt]
\multirow{6}{*}{U$\rightarrow$B}  & UDAGCN   & 1               & 1               & 0.307 \\
                                  & JHGDA    & 1.341           & 1.452           & 0.366 \\
                                  & GRADE-N  & 0.812           & 0.876           & 0.310 \\
                                  & SpecReg  & 0.483           & \underline{0.498} & 0.342 \\
                                  & HGDA     & \underline{0.471} & 0.503         & \underline{0.312} \\
                                  & $LGSA$   & \textbf{0.462}  & \textbf{0.487}  & \textbf{0.377} \\
\midrule[0.8pt]
\multirow{6}{*}{U$\rightarrow$E}  & UDAGCN   & 1               & 1               & 0.317 \\
                                  & JHGDA    & 1.402           & 1.498           & 0.320 \\
                                  & GRADE-N  & 0.823           & 0.881           & 0.\underline{348} \\
                                  & SpecReg  & \underline{0.469} & 0.512         & 0.338 \\
                                  & HGDA     & 0.486           & \underline{0.501} & 0.316 \\
                                  & $LGSA$   & \textbf{0.458}  & \textbf{0.491}  & \textbf{0.363} \\
\midrule[0.8pt]
\multirow{6}{*}{B$\rightarrow$E}  & UDAGCN   & 1               & 1               & 0.154 \\
                                  & JHGDA    & 1.367           & 1.483           & 0.177 \\
                                  & GRADE-N  & 0.804           & 0.872           & 0.195 \\
                                  & SpecReg  & 0.478           & 0.509           & \underline{0.201} \\
                                  & HGDA     & \underline{0.467} & \underline{0.496} & 0.176 \\
                                  & $LGSA$   & \textbf{0.461}  & \textbf{0.488}  & \textbf{0.228} \\
\midrule[0.8pt]
\multirow{6}{*}{A$\rightarrow$D}  & UDAGCN   & 1               & 1               & 0.369 \\
                                  & JHGDA    & 1.389           & 1.521           & 0.382 \\
                                  & GRADE-N  & 0.831           & 0.894           & 0.357 \\
                                  & SpecReg  & 0.491           & \underline{0.521} & 0.361 \\
                                  & HGDA     & \underline{0.482} & 0.526         & \underline{0.411} \\
                                  & $LGSA$   & \textbf{0.476}  & \textbf{0.503}  & \textbf{0.429} \\
\midrule[0.8pt]
\multirow{6}{*}{A$\rightarrow$C}  & UDAGCN   & 1               & 1               & 0.394 \\
                                  & JHGDA    & 1.412           & 1.538           & 0.396 \\
                                  & GRADE-N  & 0.842           & 0.901           & 0.375 \\
                                  & SpecReg  & 0.503           & \underline{0.532} & 0.372 \\
                                  & HGDA     & \underline{0.494} & 0.541         & \underline{0.415} \\
                                  & $LGSA$   & \textbf{0.488}  & \textbf{0.518}  & \textbf{0.428} \\
\midrule[0.8pt]
\multirow{6}{*}{C$\rightarrow$D}  & UDAGCN   & 1               & 1               & 0.346 \\
                                  & JHGDA    & 1.378           & 1.512           & 0.382 \\
                                  & GRADE-N  & 0.827           & 0.889           & 0.345 \\
                                  & SpecReg  & 0.498           & \underline{0.527} & 0.361 \\
                                  & HGDA     & \underline{0.487} & 0.534         & \underline{0.364} \\
                                  & $LGSA$   & \textbf{0.481}  & \textbf{0.512}  & \textbf{0.414} \\
\bottomrule[0.8pt]
\end{tabular}}
\caption{Comparison of training time, GPU memory usage, and target-domain accuracy on the Airport (U/B/E) and Citation (A/C/D) benchmarks under source sampling ratio $\rho=5\%$. Training time and memory are normalized w.r.t.\ UDAGCN. \textbf{Bold}: best; \underline{underlined}: second best.}
\label{tab:time datasets}
\end{table*}

\begin{table*}[!t]
\centering
\small
\scalebox{0.8}{\begin{tabular}{|c|c|c|c|}
\toprule[0.5pt]
Types                       & Tasks                  & $\mu$ & $\eta$ \\
\midrule[0.5pt]
\multirow{6}{*}{Airport}    & U$\rightarrow$B        & 0.5  & 0.5  \\
                            & U$\rightarrow$E        & 0.5  & 0.1  \\
                            & B$\rightarrow$U        & 0.5  & 0.5  \\
                            & B$\rightarrow$E        & 0.5  & 0.5  \\
                            & E$\rightarrow$U        & 0.5  & 0.1  \\
                            & E$\rightarrow$B        & 0.5  & 0.5  \\
\midrule[0.5pt]
\multirow{6}{*}{Citation}   & A$\rightarrow$C        & 0.1  & 0.1  \\
                            & A$\rightarrow$D        & 0.1  & 0.1  \\
                            & C$\rightarrow$A        & 0.1  & 0.5  \\
                            & C$\rightarrow$D        & 0.1  & 0.1  \\
                            & D$\rightarrow$A        & 0.1  & 0.1  \\
                            & D$\rightarrow$C        & 0.1  & 0.1  \\
\midrule[0.5pt]
\multirow{2}{*}{Social}     & B1$\rightarrow$B2      & 0.05 & 0.1  \\
                            & B2$\rightarrow$B1      & 0.05 & 0.1  \\
\midrule[0.5pt]
\multirow{2}{*}{ACM}        & A3$\rightarrow$A4      & 0.5  & 0.1  \\
                            & A4$\rightarrow$A3      & 0.1  & 0.5  \\
\bottomrule[0.5pt]
\end{tabular}}
\caption{Hyperparameter setting of $\mu$ (global-branch loss weight) and $\eta$ (local--global consistency weight) on each CSGDA task at sampling ratio $\rho=5\%$.}
\label{tab:hp_lgsa}
\end{table*}

\section{Parameter Analysis}
\label{app:param}
The effectiveness of cross-scale graph domain adaptation (CSGDA) is highly
influenced by \emph{how incomplete the sampled source graph is} and by the
local/global structural discrepancies between source and target graphs.
LGSA jointly trains a local GCN branch (to compensate for missing
neighborhood structure) and a global MLP branch (to capture sparse
distributional patterns), which are fused by an adaptive gate. Accordingly,
its overall objective combines three terms,
\[
\mathcal{L} \;=\; \mathcal{L}_{\mathrm{loc}}
\;+\;\mu\,\mathcal{L}_{\mathrm{glo}}
\;+\;\eta\,\mathcal{L}_{\mathrm{cons}},
\]
where $\mathcal{L}_{\mathrm{loc}}$ and $\mathcal{L}_{\mathrm{glo}}$ are the
local and global branch losses defined in Eq.~\ref{eq:loss-loc} and
Eq.~\ref{eq:loss-glo}, and $\mathcal{L}_{\mathrm{cons}}$ is the local--global
consistency loss applied on the confident target pseudo labels produced by
the adaptive alignment module (Sec.~\ref{sec:adaptive}). The two
hyperparameters $\mu$ and $\eta$ are selected from
$\{0.01, 0.05, 0.1, 0.5, 1\}$, providing flexibility to balance the
contributions of (i) source label supervision in each branch,
(ii) global structural alignment, and (iii) cross-branch agreement on the
target side. Their final values per task are summarised in
Table~\ref{tab:hp_lgsa}, and the per-benchmark analysis below explains how
each setting reflects the underlying cross-scale property.

\textbf{Airport Dataset.}
The Airport benchmark contains very small graphs (131--1{,}190 nodes) with
sparse connectivity and low homophily, so even a moderate sampling ratio
removes a substantial fraction of edges and produces severely truncated
source neighborhoods. In this regime, the global branch is the only
component that still observes a stable, sampling-robust signal (degree,
clustering, $k$-hop neighbourhood size), whereas the local branch is
particularly vulnerable to incomplete adjacency. We therefore use a
\emph{relatively large} $\mu\in\{0.5\}$ to let the global descriptor
distribution drive cross-domain alignment, and a \emph{moderate-to-large}
$\eta\in\{0.1, 0.5\}$ to encourage the local branch to agree with the
global branch on confident target nodes, preventing the GCN from being
misled by sparse and structurally incomplete neighborhoods.

\textbf{Citation Dataset.}
The Citation benchmark consists of medium-sized paper-citation networks
(5{,}484--9{,}360 nodes) that share a stable five-class label space and
exhibit relatively high topical homophily across domains. Even after
sampling, the residual local topology around each source node is still
largely informative, so the local GCN branch alone can already produce
reliable embeddings, and over-emphasising the global branch can blur the
fine-grained class-prototype matching used in Eq.~\ref{eq:loss-loc}. We
therefore use \emph{small} $\mu\in\{0.1\}$ and \emph{small} $\eta$
($\{0.1, 0.5\}$, with $\eta=0.5$ chosen only on \texttt{C$\to$A}, the
task with the largest source-to-target scale gap), which keeps the
classifier dominated by source supervision while still letting the global
branch provide a smooth correction.

\textbf{Social Dataset (Blog).}
The Blog graphs are dense, attribute-rich social networks with markedly
different connectivity densities between \texttt{B1} and \texttt{B2}. In
this setting, both local neighborhoods and global degree statistics are
sensitive to the random sampling of source nodes, and pushing either
branch too hard tends to overfit the sampling noise rather than the true
structural prior. We accordingly choose \emph{small} values
$\mu\!=\!0.05$ and $\eta\!=\!0.1$, which lets the two branches act as
mild regularisers for each other and keeps the overall optimisation
dominated by reliable source-side supervision and feature-space alignment.

\textbf{ACM Dataset (Homophily Shift).}
The ACM benchmark is purposely constructed to expose homophily shift:
\texttt{A3} (Paper--Subject--Paper) is highly homophilic and extremely
dense, while \texttt{A4} (Paper--Author--Paper) is sparser and far less
homophilic. The two transfer directions are therefore \emph{asymmetric},
which is directly reflected in the chosen hyperparameters. For
\texttt{A3$\to$A4}, the source graph is structurally richer than the
target, so the global branch carries most of the cross-domain signal and
we use $\mu\!=\!0.5$, $\eta\!=\!0.1$ (rely on the global branch, only
mildly enforce local--global consistency). For \texttt{A4$\to$A3}, in
contrast, the source is sparse and heterophily-dominated while the target
is dense; here the local GCN branch needs more freedom to learn its own
representation, and the consistency loss becomes the main bridge to the
target, so we instead use $\mu\!=\!0.1$, $\eta\!=\!0.5$. Across both
directions, jointly tuning $\mu$ and $\eta$ is essential to absorb the
homophily gap that single-branch GDA methods leave unaddressed.

\section{Description of Algorithm LGSA}
\label{app:algorithm}

Algorithm~\ref{algo:lgsa} summarizes the full training procedure of
\textbf{LGSA}. The cross-domain augmented source graph
$\widetilde G^{\mathrm S}$, the propagated label-signal matrix
$\widetilde{\mathbf Y}^{\mathrm S}$, and the structural descriptors
$\boldsymbol\Phi^{\mathrm S},\boldsymbol\Phi^{\mathrm T}$ depend only on
input graphs/labels and are therefore computed once before training. The
two branches and the adaptive fusion module are then jointly optimised
for $E$ epochs; the confident target set
$\mathcal V^{\mathrm T}_{\mathrm{conf}}$ and the pseudo labels
$\{\widetilde y^{\mathrm T}_{v}\}$ are refreshed once per epoch using
\emph{detached} predictions, so no gradient is back-propagated through
pseudo-label selection. We use $E$ for the maximum number of epochs to
avoid notational clash with the consistency-loss coefficient $\eta$ in
Eq.~\ref{eq:loss-total}.

\begin{algorithm}[H]
\RestyleAlgo{ruled}
\SetAlgoLined
\caption{The proposed algorithm \textbf{LGSA}}
\label{algo:lgsa}
\SetKwInput{Input}{Input}
\SetKwInput{Output}{Output}
\KwIn{Subsampled source graph
$G^{\mathrm S}=\{\mathcal V^{\mathrm S},\mathcal E^{\mathrm S},\mathbf A^{\mathrm S},\mathbf X^{\mathrm S},\mathbf Y^{\mathrm S}\}$;
target graph
$G^{\mathrm T}=\{\mathcal V^{\mathrm T},\mathcal E^{\mathrm T},\mathbf A^{\mathrm T},\mathbf X^{\mathrm T}\}$;
augmentation size $M$; propagation steps $T$ and teleport $\alpha$;
pseudo-label threshold $\tau_p$; contrastive temperature $\tau_c$;
trade-offs $\mu,\eta$; maximum epochs $E$.}

\tcp{One-time pre-processing}
For each $v_s\!\in\!\mathcal V^{\mathrm S}$, compute
$\mathcal N_{\mathrm{aug}}(v_s)
=\operatorname{TopM}_{v_t\in\mathcal V^{\mathrm T}}
\cos(\mathbf x^{\mathrm S}_{v_s},\mathbf x^{\mathrm T}_{v_t})$\;
Build augmented source graph $\widetilde G^{\mathrm S}$ via Eq.~\ref{eq:aug-edges}\;
Propagate label signals on $\widetilde{\mathbf A}^{\mathrm S}$ for $T$ steps with teleport $\alpha$ to obtain $\widetilde{\mathbf Y}^{\mathrm S}$\;
Compute structural descriptors $\boldsymbol\Phi^{\mathrm S},\boldsymbol\Phi^{\mathrm T}$ from $\bigl(\deg(v),c(v),n_2(v),n_3(v)\bigr)$\;
Initialize $\mathcal V^{\mathrm T}_{\mathrm{conf}}\!\leftarrow\!\varnothing$\;

\For{$it=1$ \KwTo $E$}{
    \tcp{Local branch over $\widetilde G^{\mathrm S}$ and $G^{\mathrm T}$}
    $\mathbf H_{\mathrm{loc}}^{\mathrm S}\!\leftarrow\!\mathrm{GCN}_{\mathrm{loc}}\!\bigl(\widetilde{\mathbf A}^{\mathrm S},[\widetilde{\mathbf X}^{\mathrm S}\,\|\,\widetilde{\mathbf Y}^{\mathrm S}]\bigr)$ restricted to $\mathcal V^{\mathrm S}$;\quad
    $\mathbf H_{\mathrm{loc}}^{\mathrm T}\!\leftarrow\!\mathrm{GCN}_{\mathrm{loc}}\!\bigl(\mathbf A^{\mathrm T},[\mathbf X^{\mathrm T}\,\|\,\mathbf 0]\bigr)$\;
    Local logits $\mathbf Z_{\mathrm{loc}}^{\mathrm S},\mathbf Z_{\mathrm{loc}}^{\mathrm T}$ via the shared linear classifier\;

    \tcp{Global branch over $[\mathbf X\,\|\,\boldsymbol\Phi]$}
    $\mathbf H_{\mathrm{glo}}^{\mathrm S}\!\leftarrow\!\mathrm{MLP}\!\bigl([\mathbf X^{\mathrm S}\,\|\,\boldsymbol\Phi^{\mathrm S}]\bigr)$;\quad
    $\mathbf H_{\mathrm{glo}}^{\mathrm T}\!\leftarrow\!\mathrm{MLP}\!\bigl([\mathbf X^{\mathrm T}\,\|\,\boldsymbol\Phi^{\mathrm T}]\bigr)$\;
    Global logits $\mathbf Z_{\mathrm{glo}}^{\mathrm S},\mathbf Z_{\mathrm{glo}}^{\mathrm T}$ via the shared linear classifier\;

    \tcp{Adaptive GCN--MLP fusion}
    Compute per-node reliabilities $r_{\mathrm{loc},v},r_{\mathrm{glo},v}$ by Eq.~\ref{eq:reliability}\;
    $\gamma_v\!\leftarrow\!\sigma\!\bigl(\mathrm{softplus}(\omega_g)(r_{\mathrm{loc},v}-r_{\mathrm{glo},v})+b_g\bigr)$\;
    $\mathbf h_v\!\leftarrow\!\gamma_v\mathbf h_{\mathrm{loc},v}+(1-\gamma_v)\mathbf h_{\mathrm{glo},v}$,\quad
    $\mathbf z_v\!\leftarrow\!\mathbf h_v\mathbf W_o+\mathbf b_o$\;

    \tcp{Pseudo-label refresh (detached) and prototype update}
    $\mathcal V^{\mathrm T}_{\mathrm{conf}}\!\leftarrow\!\bigl\{v\!\in\!\mathcal V^{\mathrm T}:\max_c[\mathrm{softmax}(\mathbf z^{\mathrm T}_v)]_c\!\geq\!\tau_p\bigr\}$,\quad
    $\widetilde y^{\mathrm T}_v\!\leftarrow\!\arg\max_c(\mathbf z^{\mathrm T}_v)_c$\;
    Update target class prototypes $\{\bar{\mathbf h}_{\mathrm{loc},c}^{\mathrm T}\}_{c=1}^{C}$ on $\mathcal V^{\mathrm T}_{\mathrm{conf}}$ for use in Eq.~\ref{eq:loss-loc}\;

    \tcp{Local--global consistency}
    Compute projections $\mathbf q^{\mathrm T}_{\mathrm{loc},v},\mathbf q^{\mathrm T}_{\mathrm{glo},v}$ by Eq.~\ref{eq:proj}\;

    \tcp{Loss aggregation and parameter update}
    Compute $\mathcal L_{\mathrm{loc}},\mathcal L_{\mathrm{glo}},\mathcal L_{\mathrm{fuse}},\mathcal L_{\mathrm{cons}}$ by Eqs.~\ref{eq:loss-loc},~\ref{eq:loss-glo},~\ref{eq:loss-fuse},~\ref{eq:loss-cons}\;
    Compute the overall loss
    $\mathcal L\!\leftarrow\!\mathcal L_{\mathrm{fuse}}+\mu\mathcal L_{\mathrm{glo}}+(1-\mu)\mathcal L_{\mathrm{loc}}+\eta\mathcal L_{\mathrm{cons}}$ (Eq.~\ref{eq:loss-total})\;
    Update all parameters of the framework by back-propagating $\mathcal L$\;
}

Predict the labels of target-graph nodes:\;
$\widehat{\mathbf Y}^{\mathrm T}\!\leftarrow\!\arg\max\,\mathrm{softmax}(\mathbf Z^{\mathrm T})$ from the trained model\;
\KwOut{Classification result $\widehat{\mathbf Y}^{\mathrm T}$}
\end{algorithm}

\section{Additional Ablation Results on Citation and ACM/Blog Benchmarks}
\label{app:ablation_citation}

We complement the ablation study of Sec.~\ref{sec:ablation} (Airport) with results on
the remaining benchmarks: six transfers among the citation networks
\emph{ACMv9} (A), \emph{DBLPv7} (D), and \emph{Citationv1} (C), and four
transfers among two ACM time-splits (A3, A4) and two Blog domains
(B1, B2). The three ablated variants LGSA$_1$, LGSA$_2$, LGSA$_3$, the
sample rates $\rho\!\in\!\{1\%,5\%,10\%\}$, and all hyperparameters are
identical to the main experiments.

\begin{figure}[t]
\centering
\includegraphics[width=\linewidth]{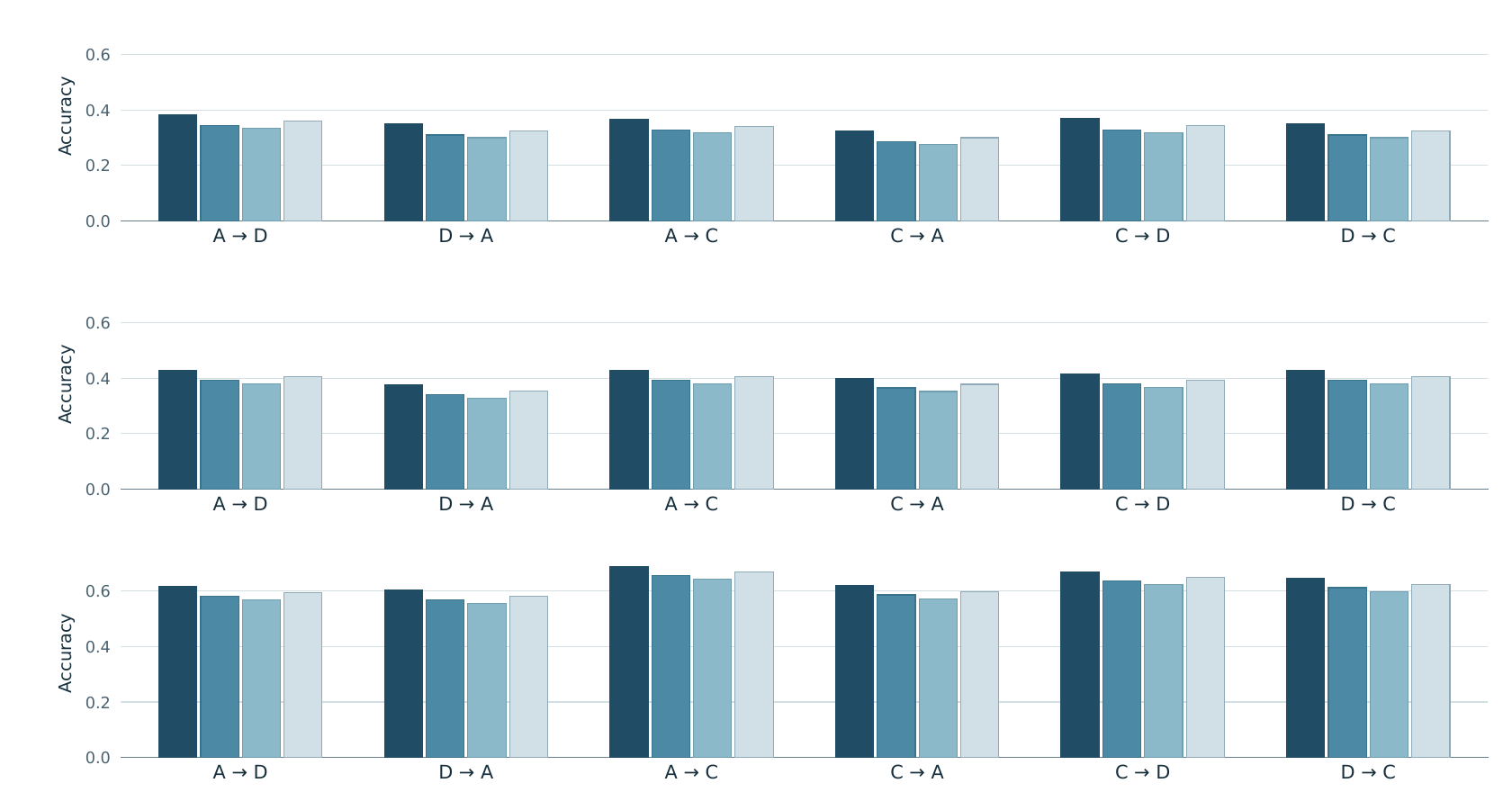}
\caption{Ablation study on the citation benchmarks across the six
transfers among \emph{ACMv9} (A), \emph{DBLPv7} (D), and
\emph{Citationv1} (C). From left to right: $\rho=1\%$, $5\%$, $10\%$.
The full LGSA outperforms LGSA$_1$ (no cross-domain augmentation),
LGSA$_2$ (no global branch), and LGSA$_3$ (uniform fusion, no
$\mathcal L_{\mathrm{cons}}$) on every transfer; LGSA$_2$ is
consistently the most damaging variant, and the gap widens as $\rho$
decreases.}
\label{fig:ablation_citation}
\end{figure}

\begin{figure}[t]
\centering
\includegraphics[width=\linewidth]{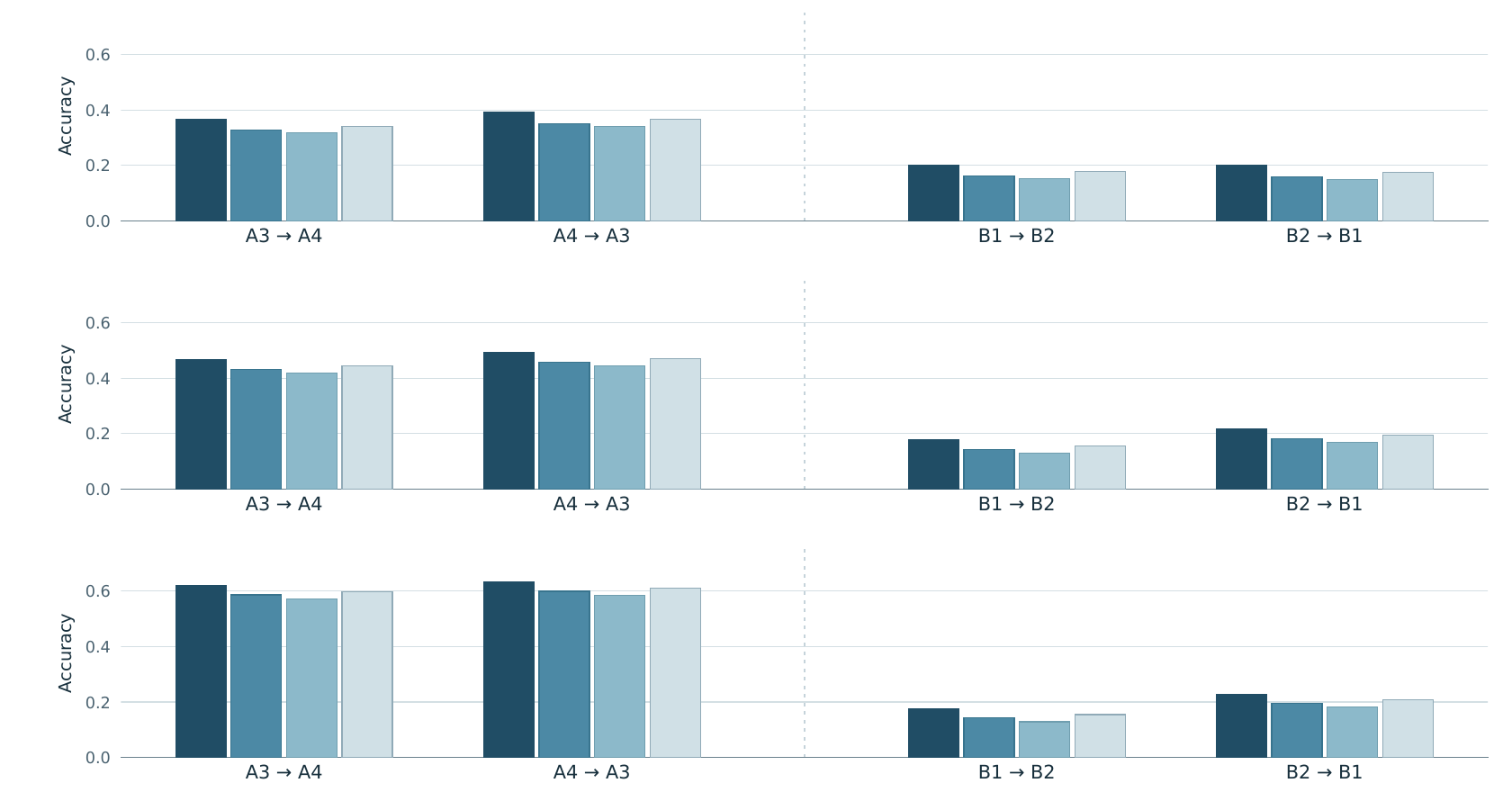}
\caption{Ablation study on the ACM time-split (A3, A4) and Blog
(B1, B2) benchmarks across the four transfers
$\text{A3}\!\rightarrow\!\text{A4}$, $\text{A4}\!\rightarrow\!\text{A3}$,
$\text{B1}\!\rightarrow\!\text{B2}$, $\text{B2}\!\rightarrow\!\text{B1}$.
From left to right: $\rho=1\%$, $5\%$, $10\%$. Trends match those on
Airport and the citation benchmarks: the full LGSA dominates every
variant, LGSA$_2$ is the most damaging ablation, and the per-component
contributions grow monotonically as $\rho$ shrinks.}
\label{fig:ablation_acmblg}
\end{figure}

Figures~\ref{fig:ablation_citation} and~\ref{fig:ablation_acmblg} show
that the conclusions drawn on Airport carry over without exception:
\begin{itemize}
    \item The full \textbf{LGSA} dominates all three variants on every
    $(\text{source}\!\rightarrow\!\text{target},\rho)$ pair.
    \item Removing the global branch (LGSA$_2$) is again the most damaging
    ablation, costing on average ${\sim}5\%$ accuracy and re-confirming
    that the descriptor $\boldsymbol\phi(v)$ together with its
    mean-embedding alignment is indispensable for absorbing the
    sampling-induced first-moment shift on $\boldsymbol\Phi$.
    \item Removing cross-domain augmentation (LGSA$_1$) and the adaptive
    fusion (LGSA$_3$) yield smaller but consistent drops of ${\sim}3$–$4\%$
    and ${\sim}2$–$3\%$, respectively.
    \item The same monotone trend in $\rho$ holds: every component
    contributes more as $\rho$ shrinks, with the largest gaps at
    $\rho=1\%$, where CSGDA is hardest.
\end{itemize}

\section{Datasets}
\label{app:datasets}

We evaluate our method on four families of GDA benchmarks—\textbf{Airport}, \textbf{Citation}, \textbf{Social}, and \textbf{ACM}—covering air-traffic, citation, blogger-interaction, and academic co-occurrence networks. The detailed statistics are summarized in Table~\ref{tab:datasets}.

\begin{table*}[!t]
\centering
\small
\caption{Statistics of the datasets used in our experiments.}
\scalebox{1}{
\begin{tabular}{|c|c|c|c|c|}
\toprule
Types & Datasets & \#Node & \#Edge & \#Label \\
\midrule
\multirow{3}{*}{Airport}  & USA        & 1{,}190 & 13{,}599   & \multirow{3}{*}{4} \\
                          & Brazil     & 131     & 1{,}038    & \\
                          & Europe     & 399     & 5{,}995    & \\
\midrule
\multirow{3}{*}{Citation} & ACMv9      & 9{,}360 & 15{,}556   & \multirow{3}{*}{5} \\
                          & Citationv1 & 8{,}935 & 15{,}098   & \\
                          & DBLPv7     & 5{,}484 & 8{,}117    & \\
\midrule
\multirow{2}{*}{Social}   & Blog1      & 2{,}300 & 33{,}471   & \multirow{2}{*}{6} \\
                          & Blog2      & 2{,}896 & 53{,}836   & \\
\midrule
\multirow{2}{*}{ACM}      & ACM3       & 3{,}025 & 2{,}221{,}699 & \multirow{2}{*}{3} \\
                          & ACM4       & 4{,}019 & 57{,}853   & \\
\bottomrule
\end{tabular}}
\label{tab:datasets}
\end{table*}

\paragraph{Airport.}
The Airport benchmark~\cite{ribeiro2017struc2vec} consists of three air-traffic networks collected from the USA (\textbf{U}), Brazil (\textbf{B}), and Europe (\textbf{E}). Each node corresponds to an airport and each edge denotes the existence of a commercial flight between two airports. Node labels indicate four levels of airport activity, quantized from passenger flow, so that the classification task reflects the structural role of each airport in its national air-traffic system. Since the three networks differ substantially in size (from 131 to 1{,}190 nodes) yet share the same label semantics, this benchmark is a canonical testbed for cross-scale and cross-region GDA.

\paragraph{Citation.}
The Citation benchmark~\cite{wu2020unsupervised} contains three paper-citation networks—\textbf{ACMv9} (\textbf{A}), \textbf{Citationv1} (\textbf{C}), and \textbf{DBLPv7} (\textbf{D})—extracted from ArnetMiner. Nodes are research papers and edges denote citation relations. Each paper is represented by a bag-of-words feature derived from its title/abstract and is labeled with one of five research areas shared across all three networks. The three graphs are collected from different sources and time periods, leading to non-trivial feature, structure, and label-distribution shifts that are widely used to benchmark cross-domain node classification.

\paragraph{Social.}
The Social benchmark consists of two BlogCatalog~\cite{li2015unsupervised} networks, \textbf{Blog1} (\textbf{B1}) and \textbf{Blog2} (\textbf{B2}). Nodes correspond to bloggers and edges encode friendship relations on the BlogCatalog platform. Each blogger is associated with one of six interest categories. The two graphs are crawled from disjoint sub-communities of the same platform, sharing the label space but exhibiting different connectivity densities and topical mixtures, which makes them well suited for evaluating transfer between social subgraphs.

\paragraph{ACM (homophily-shift).}
To probe the behavior of GDA methods under \emph{homophily distribution shift}, we additionally use two ACM-derived graphs constructed on the \emph{same} set of papers but with \emph{different} relations: \textbf{ACM3} (\textbf{A3}) is built from the ACM Paper-Subject-Paper meta-path~\cite{fan2020one2multi}, and \textbf{ACM4} (\textbf{A4}) is built from the ACM Paper-Author-Paper meta-path~\cite{fu2020magnn}. Both graphs share the same three-class label space (research field), but the subject-based view is highly homophilic and extremely dense (over $2.2\times 10^{6}$ edges on $\sim$3K nodes), whereas the author-based view is much sparser and exhibits a markedly lower homophily ratio. This pair therefore isolates the effect of homophily shift while controlling for label semantics.

\end{document}